\documentclass[letterpaper]{article}
\usepackage[preprint]{aaai2027}

\usepackage[hyphens]{url}
\usepackage{graphicx}
\usepackage{natbib}
\usepackage{caption}
\usepackage{booktabs}
\usepackage{amsfonts}
\usepackage{amsmath,amssymb,bm}
\newcommand{\vect}[1]{\mathbf{#1}}
\newcommand{\mat}[1]{\mathbf{#1}}

\newcommand{\op}[1]{\operatorname{#1}}
\newcommand{\ones}{\mathbf{1}}
\newcommand{\Id}{\mathbf{I}}

\usepackage{nicefrac}
\usepackage{xcolor}
\usepackage{multirow}

\usepackage{algorithm}
\usepackage{algorithmic}
\newcommand{\algref}[1]{\hfill \(\triangleright\) #1} 

\usepackage{amsthm}

\newtheorem{theorem}{Theorem}

\usepackage{xspace}

\newcommand{\method}{PrismCache\xspace}

\usepackage{booktabs}
\usepackage{multirow}
\usepackage{makecell}
\usepackage{array}

\title{Separating Weight-Derived and Activation-Dependent Components of Adjacent-Layer KV Dependencies for KV Cache Compression}

\author{
    Lixinran Tang\textsuperscript{\rm 1},
    Wenxuan Zhou\textsuperscript{\rm 1},
    Zhihao Qu\textsuperscript{\rm 1}\corresponding,
    Shihong Hu\textsuperscript{\rm 1},
    Baoliu Ye\textsuperscript{\rm 2}
}

\affiliations{
    \textsuperscript{\rm 1}Key Laboratory of Water Big Data Technology of Ministry of Water Resources,\\
    Hohai University, Nanjing, China\\
    \textsuperscript{\rm 2}State Key Laboratory for Novel Software Technology,\\
    Nanjing University, Nanjing, China\\
    \{tanglixinran, zhouwx, quzhihao, shihonghu\}@hhu.edu.cn,
    yebl@nju.edu.cn
} 

\begin{document}
\maketitle

\begin{abstract}
Key-value (KV) cache compression is essential for reducing the persistent memory footprint of long-context large language model inference. However, existing methods either suffer substantial quality degradation under extremely low-bit compression or rely on calibration data and predictor fitting. In this paper, we show that the exact dependency between adjacent-layer KV caches can be decomposed into a weight-derived static mapping and an activation-dependent dynamic mapping. Based on this insight, we propose PrismCache, a training-free predictive KV cache compression framework that separates these two components through the Weight-Derived Base Transform (WBT) and the Chunk-Level Correction (CLC). The WBT derives shared closed-form adjacent-layer predictors solely from model weights to capture the static component. These predictors remain fixed throughout inference. The CLC adapts WBT predictions to activation-dependent variations via a lightweight per-channel diagonal affine correction, while compressing the remaining prediction residuals to capture the dynamic component. 
Experiments under extremely low-bit settings show that PrismCache
reduces WikiText-2 perplexity by about 17\% and improves LongBench
scores by about 11\% on average compared with representative
calibration-free baselines. Meanwhile, PrismCache achieves
performance competitive with calibration-based baselines,
while requiring neither calibration data nor predictor training.
\end{abstract}

\section{Introduction}
\label{sec:introduction}

Key-value (KV) caches have become a major memory bottleneck in long-context inference for large language models (LLMs)~\cite{kwon2023efficient, yuan2024kv, miao2025efficientserving, jiang2025fusespill, behnam2025rocketkv}.
During autoregressive decoding, KV caches store key and value states of previous tokens to avoid recomputation, resulting in a memory footprint that grows linearly with the sequence length. Reducing KV cache footprint is therefore critical for efficient LLM inference. 
Among existing approaches, KV cache compression attracts increasing attention due to its simplicity and compatibility with various LLMs and decoding strategies~\cite{yuan2024kv, li2025surveykv, zhao2026buzz}.

Existing KV cache compression methods can be broadly divided into direct compression and predictive compression approaches. Direct compression methods reduce memory footprint through techniques such as quantization~\cite{liu2024kivi, liu2024unlocking, hooper2024kvquant, zhang2024kv, tao2025asymkv, joshi2025tada, li2025commvq, liu2026pmkvq, zandieh2026turboquant} and pruning~\cite{liu2023scissorhands, zhang2023h2o, li2024snapkv, zhang2025clusterattn, qin2025cake, xu2025think, zhao2026buzz}. 
However, these methods often suffer from noticeable performance degradation under aggressive compression. 
In contrast, predictive compression methods~\cite{yan2025recalkv,shutova2025cache,hao2026deltakv,shaikh2026linear} exploit dependencies among KV caches to predict target KV states and compress only the information not captured by these predictions. By reducing the amount of information to be compressed, these predictive approaches can better preserve quality under aggressive compression.

\begin{figure*}[t]
    \centering
    \includegraphics[width=0.9\textwidth]{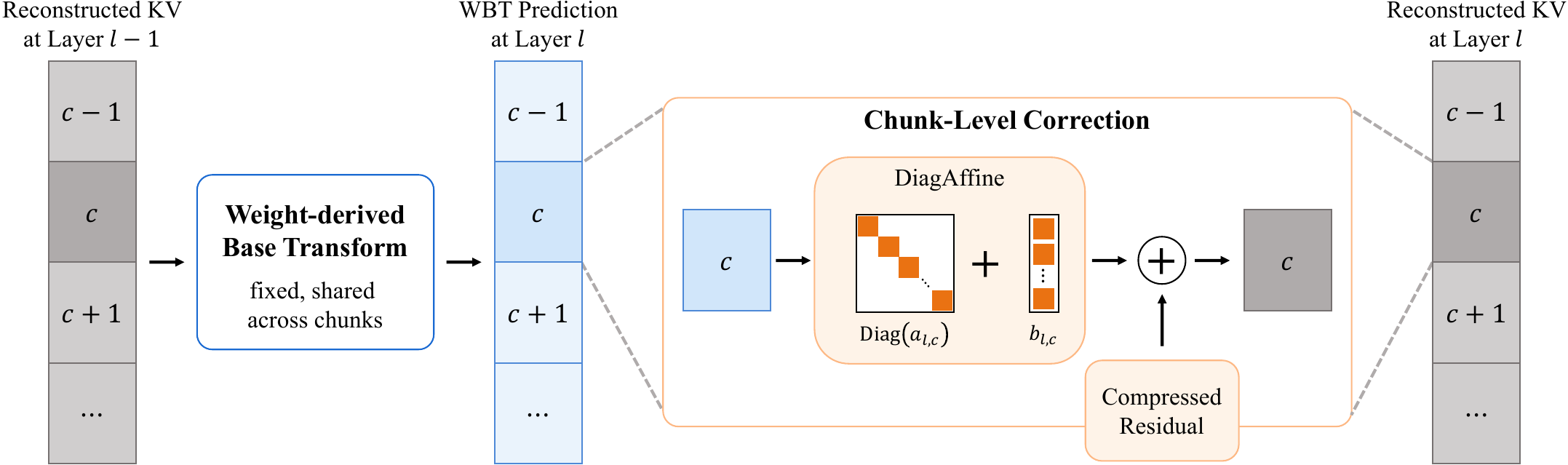}
    \caption{Overview of \method.}
    \label{fig:prismcache_overview}
\end{figure*}

A representative example of predictive compression is AQUA-KV~\cite{shutova2025cache}, which learns linear mappings between adjacent-layer KV caches from calibration data to predict one layer's KV cache from the previous layer.
While achieving promising compression performance, such learned mappings inevitably introduce additional calibration overhead and may raise generalization issues when the calibration distribution differs from downstream workloads.
In this paper, we show that the exact dependency between adjacent-layer KV caches can be decomposed into two linear mappings: a weight-derived static mapping and an activation-dependent dynamic mapping (see Theorem~\ref{theorem:key} and Theorem~\ref{theorem:value}). 
The static mapping is determined solely by model weights, eliminating the reliance on calibration data.

Based on this insight, we develop a calibration-free KV cache compression framework, \method, that explicitly separates KV dependencies into static and dynamic mappings.
As illustrated in Figure~\ref{fig:prismcache_overview}, \method consists of two key components, namely Weight-Derived Base Transform (WBT) and Chunk-Level Correction (CLC). 
WBT derives adjacent-layer predictors directly from model weights to capture the static dependency without requiring calibration data.
CLC further refines WBT predictions through a lightweight per-channel diagonal affine correction and compresses the remaining prediction residuals to approximate the activation-dependent dynamic component.

Our contributions are summarized as follows:
\begin{itemize}
\item We prove that the dependency between adjacent-layer KV caches can be exactly decomposed into a weight-derived static mapping and an activation-dependent dynamic mapping. This finding demonstrates that the static mapping can be directly obtained from model weights without calibration data.

\item Based on this insight, we propose a calibration-free KV cache compression framework, \method, comprising WBT for static prediction and CLC for dynamic compensation.

\item Experiments show that \method generally outperforms
representative calibration-free baselines under extremely low-bit
settings while achieving performance competitive with calibration-based
baselines, without requiring calibration data or predictor training.
\end{itemize}

\section{Related Work}
\label{sec:related_work}

\paragraph{Direct KV cache compression.}
Direct compression reduces KV cache memory by evicting tokens,
quantizing KV states, or sharing representations across layers.
Token eviction approaches identify less important tokens and discard
their cached states, including StreamingLLM~\cite{xiao2024efficient},
H$_2$O~\cite{zhang2023h2o}, and SnapKV~\cite{li2024snapkv}.
Quantization-based methods preserve the cache structure while
representing KV states with fewer bits.
KIVI~\cite{liu2024kivi} proposes a tuning-free 2-bit KV cache
quantization method with asymmetric granularity, using per-channel
quantization for Key states and per-token quantization for Value states.
KVQuant~\cite{hooper2024kvquant} enables accurate sub-4-bit KV cache
quantization by exploiting the distribution characteristics of Key
and Value states.
AsymKV~\cite{tao2025asymkv} further explores asymmetric and layer-wise
quantization configurations for KV caches.
TurboQuant~\cite{zandieh2026turboquant} introduces online vector
quantization algorithms for minimizing MSE distortion and enabling
unbiased inner-product estimation.
Cross-layer sharing methods reduce storage redundancy by sharing
or merging cache representations across layers.
MiniCache~\cite{NEURIPS2024_fd070571} merges the directional
components of KV states across adjacent layers while preserving
their individual magnitudes.
XQuant~\cite{yang2025xquant} introduces data-free calibration and
cross-layer KV cache compression by sharing quantized representations
while retaining layer-specific quantization parameters.
CommonKV~\cite{wang2025commonkvcompressingkvcache} employs SVD-based
cross-layer parameter sharing to facilitate the merging and
reconstruction of latent KV representations.

\paragraph{Predictive KV cache compression.}
Predictive compression methods exploit dependencies among KV states
or their underlying representations to predict target states from
other available states and compress only the information not captured
by these predictions.
XQuant-CL~\cite{tomar2025xquantbreakingmemorywall} exploits cross-layer
dependencies in input activations by quantizing their differences
and rematerializing KV states during inference.
AQUA-KV~\cite{shutova2025cache} trains predictors to exploit
inter-layer and intra-layer dependencies in KV caches and quantizes
the resulting prediction residuals.
DeltaKV~\cite{hao2026deltakv} exploits inter-token dependencies
through learned residual representations for KV reconstruction.
Other approaches exploit inter-head dependencies through
head-level KV prediction~\cite{shaikh2026linear}.
\method derives cross-layer KV predictors directly from model
weights and employs chunk-level affine corrections to adapt
to activation-dependent variations, without requiring calibration
data or offline predictor training.

\section{Theoretical Findings}
\label{sec:theoretical_findings}

\subsection{Exact Decomposition of Adjacent-Layer KV Dependency}
\label{subsec:exact_decomposition}

We show that the exact dependency between adjacent-layer full-precision
KV caches can be decomposed into a weight-derived static mapping and an
activation-dependent dynamic mapping.

For a chunk \(c\) of \(T_c\) consecutive tokens, let
\(\mat{Z}_{l,c}\) denote the hidden states entering the attention module
at layer \(l\). Stacking the Key and Value projection matrices of all KV
heads and concatenating their biases gives
\begin{align}
\mat{K}_{l,c}
&=
\mat{Z}_{l,c}\mat{W}_{\mathrm{K}}^{l\top}
+\ones\vect{b}_{\mathrm{K}}^{l\top},
\label{eq:key_projection_main}\\
\mat{V}_{l,c}
&=
\mat{Z}_{l,c}\mat{W}_{\mathrm{V}}^{l\top}
+\ones\vect{b}_{\mathrm{V}}^{l\top}.
\label{eq:value_projection_main}
\end{align}

For \(l>0\), define
\begin{align}
\mat{A}_{l-1}
&=
\bigl[
\mat{W}_{\mathrm{K}}^{(l-1)\top},
\mat{W}_{\mathrm{V}}^{(l-1)\top}
\bigr],
\label{eq:base_A_main}\\
\mat{P}_l
&=
\bigl(
\Id
-
\mat{W}_{\mathrm{K}}^{l\top}
\bigl(\mat{W}_{\mathrm{K}}^{l\top}\bigr)^{+}
\bigr)
\mat{W}_{\mathrm{V}}^{l\top},
\label{eq:base_P_main}
\end{align}
where \((\cdot)^{+}\) denotes the Moore--Penrose
pseudoinverse.
We have the following two theorems.

\begin{theorem}[Exact Decomposition for Key]
\label{theorem:key}
For \(l>0\) and any chunk \(c\),
\begin{align}
\mat{K}_{l,c}
&=
[\mat{K}_{l-1,c},\mat{V}_{l-1,c}]
\mat{W}_{\mathrm{b},l}^{\mathrm{K}}
+\ones\bigl(\vect{b}_{\mathrm{b},l}^{\mathrm{K}}\bigr)^\top
+\mat{U}_{l,c}^{\mathrm{K}},
\label{eq:key_base_main}
\end{align}
where
\begin{align}
\mat{W}_{\mathrm{b},l}^{\mathrm{K}}
&=
\mat{A}_{l-1}^{+}
\bigl(
\mat{W}_{\mathrm{K}}^{l\top}
-
\mat{W}_{\mathrm{K}}^{(l-1)\top}
\bigr)
+ [\Id, \mat{0}]^\top,
\label{eq:key_wbase_main}\\
\bigl(\vect{b}_{\mathrm{b},l}^{\mathrm{K}}\bigr)^\top
&=
\bigl(\vect{b}_{\mathrm{K}}^{l}\bigr)^\top
-
\bigl[
\bigl(\vect{b}_{\mathrm{K}}^{l-1}\bigr)^\top,
\bigl(\vect{b}_{\mathrm{V}}^{l-1}\bigr)^\top
\bigr]
\mat{W}_{\mathrm{b},l}^{\mathrm{K}},
\label{eq:key_bbase_main}\\
\mat{U}_{l,c}^{\mathrm{K}}
&=
\bigl(
\mat{Z}_{l,c}-\mat{Z}_{l-1,c}
\bigr)
\mat{W}_{\mathrm{K}}^{l\top}
\nonumber\\
&\quad
+
\mat{Z}_{l-1,c}
\bigl(
\Id-\mat{A}_{l-1}\mat{A}_{l-1}^{+}
\bigr)
\mat{W}_{\mathrm{K}}^{l\top}.
\label{eq:key_nonlinear_main}
\end{align}
\end{theorem}

\begin{theorem}[Exact Decomposition for Value]
\label{theorem:value}
For \(l>0\) and any chunk \(c\),
\begin{align}
\mat{V}_{l,c}
&=
[\mat{K}_{l,c},\mat{K}_{l-1,c},\mat{V}_{l-1,c}]
\mat{W}_{\mathrm{b},l}^{\mathrm{V}}
+\ones\bigl(\vect{b}_{\mathrm{b},l}^{\mathrm{V}}\bigr)^\top
+\mat{U}_{l,c}^{\mathrm{V}},
\label{eq:value_base_main}
\end{align}
where
\begin{align}
\mat{W}_{\mathrm{b},l}^{\mathrm{V}}
&=
\begin{bmatrix}
\bigl(\mat{W}_{\mathrm{K}}^{l\top}\bigr)^{+}
\mat{W}_{\mathrm{V}}^{l\top}\\
\mat{A}_{l-1}^{+}\mat{P}_l
\end{bmatrix},
\label{eq:value_wbase_main}\\
\bigl(\vect{b}_{\mathrm{b},l}^{\mathrm{V}}\bigr)^\top
&=
\bigl(\vect{b}_{\mathrm{V}}^{l}\bigr)^\top
-
\bigl[
\bigl(\vect{b}_{\mathrm{K}}^{l}\bigr)^\top,
\bigl(\vect{b}_{\mathrm{K}}^{l-1}\bigr)^\top,
\bigl(\vect{b}_{\mathrm{V}}^{l-1}\bigr)^\top
\bigr]
\mat{W}_{\mathrm{b},l}^{\mathrm{V}},
\label{eq:value_bbase_main}\\
\mat{U}_{l,c}^{\mathrm{V}}
&=
\mat{Z}_{l-1,c}
\bigl(
\Id-\mat{A}_{l-1}\mat{A}_{l-1}^{+}
\bigr)
\mat{P}_l
\nonumber\\
&\quad
+
\bigl(
\mat{Z}_{l,c}-\mat{Z}_{l-1,c}
\bigr)
\mat{P}_l.
\label{eq:value_nonlinear_main}
\end{align}
\end{theorem}

The complete derivations are provided in the
extended version of this paper.
Theorems~\ref{theorem:key} and~\ref{theorem:value} are exact identities
for full-precision KV states. Their static mappings depend only on model
weights and biases, whereas
\(\mat{U}_{l,c}^{\mathrm{K}}\) and
\(\mat{U}_{l,c}^{\mathrm{V}}\)
depend on inference-time activations. 
Since Value states generally contain richer information than Key states~\cite{sun2025shadowkv}, the Value identity additionally conditions on the current-layer Key, which provides information beyond the previous-layer KV states.

\begin{figure}[t]
\centering
\includegraphics[width=0.9\columnwidth]{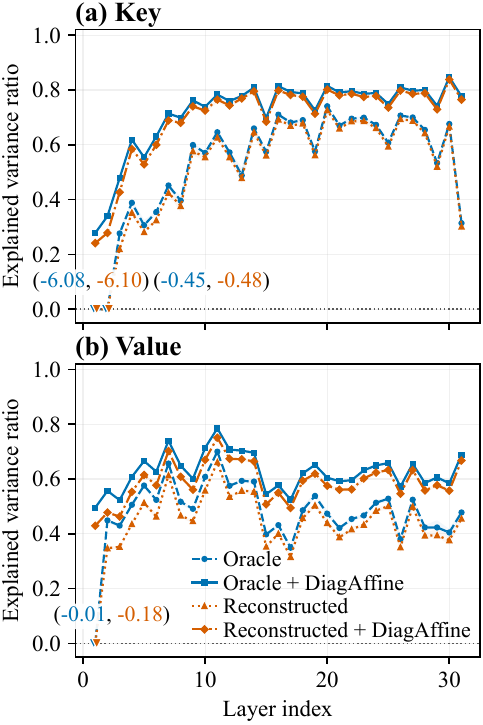}
\caption{Layer-wise explained variance ratio of the weight-derived static mapping
on Llama3.1-8B for (a) Key and (b) Value. Oracle uses full-precision
KV cache inputs, whereas Reconstructed follows recursive decoding with
HIGGS~\cite{malinovskii2025higgs} 2-bit residual quantization. Negative
values are displayed as zero and marked separately.
}
\label{fig:wbt_layerwise_evr}
\end{figure}

\subsection{Motivation}
\label{subsec:wbt_motivation}

The above decomposition naturally raises the question of whether
the weight-derived static component alone provides sufficient
predictive capability.

As shown by the Oracle results in Figure~\ref{fig:wbt_layerwise_evr},
although the explained variance ratio varies across layers, the
weight-derived static component explains a non-negligible fraction
of KV cache variance across many layers.
This observation motivates exploiting the weight-derived component for
calibration-free prediction while approximating the remaining
activation-dependent component through additional compression mechanisms.

\section{\method}
\label{sec:methodology}

\begin{figure*}[t]
\centering
\includegraphics[width=\textwidth]{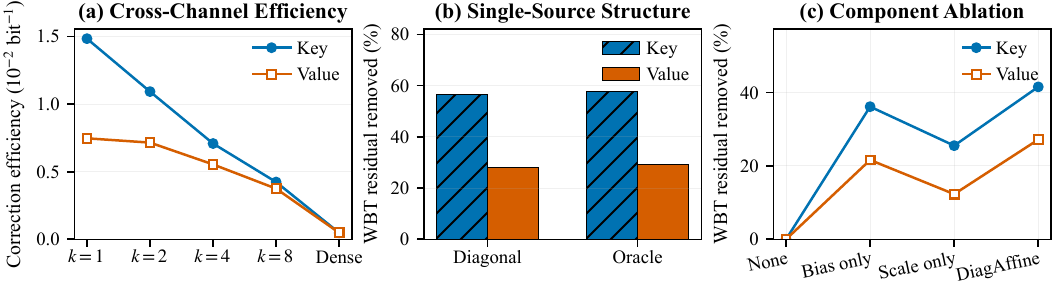}
\caption{Correction structure analysis on Llama3.1-8B. (a) Correction efficiency of sparse and dense linear corrections with different numbers of source channels (\(k\)). (b) Residual reduction of single-source corrections using the target channel and per-chunk oracle sources. (c) Residual reduction of different affine correction variants. Key and Value results are reported separately.}
\label{fig:ccm_design}
\end{figure*}

\begin{figure}[t]
\centering
\includegraphics[width=0.9\columnwidth]{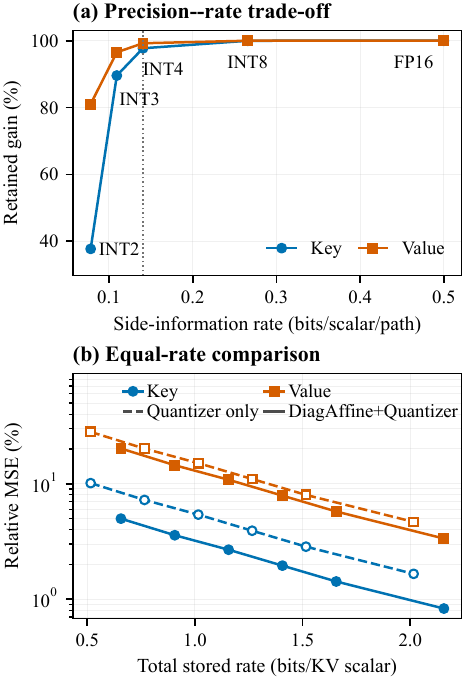}
\caption{
Side-information precision and storage allocation on Llama3.1-8B with HIGGS as the residual quantizer
(\(T_c=64\), \(G_{\mathrm{side}}=64\), \(b_{\mathrm{meta}}=16\); only \(q_{\mathrm{side}}\) varies).
(a) Retained \(\op{DiagAffine}\) improvement under different side-information precisions according to Eq.~\eqref{eq:diag_side_overhead_single}; the adopted INT4 setting is marked.
(b) Relative reconstruction MSE under equal total storage. Combining \(\op{DiagAffine}\) with residual quantization produces lower error than quantizer-only compression.
}
\label{fig:side_information}
\end{figure}

\method is a training-free predictive KV cache compression framework.
First, the Weight-Derived Base Transform (WBT) derives fixed
adjacent-layer KV predictors from model weights. Second, the Chunk-Level
Correction (CLC) compensates for the remaining prediction errors through
lightweight chunk-level corrections and residual compression. Finally,
WBT and CLC are integrated into a recursive KV cache encoding and
decoding framework.

\subsection{Weight-Derived Base Transform}
\label{subsec:base_transform}
WBT adopts the weight-derived static mappings in
Theorems~\ref{theorem:key} and~\ref{theorem:value}
as fixed adjacent-layer KV predictors.
The corresponding parameters
\(\mat{W}_{\mathrm{b},l}^{\mathrm{K}}\),
\(\vect{b}_{\mathrm{b},l}^{\mathrm{K}}\),
\(\mat{W}_{\mathrm{b},l}^{\mathrm{V}}\), and
\(\vect{b}_{\mathrm{b},l}^{\mathrm{V}}\)
are computed once for each layer from the model weights and remain fixed
throughout inference.\footnote{In our implementation, pseudoinverses are computed via
truncated SVD for numerical stability~\cite{hansen1990truncated}.}

Although these mappings are derived for full-precision KV states,
WBT applies them to reconstructed states
\(\widehat{\mat{K}}_{l,c}\) and
\(\widehat{\mat{V}}_{l,c}\)
during compressed inference, where full-precision KV states cannot
be persistently stored.
The reconstructed inputs preserve predictive capability close to
full-precision inputs (Figure~\ref{fig:wbt_layerwise_evr}).
For \(l>0\), WBT computes
\begin{align}
\mat{X}_{l,c}^{\mathrm{K}}
&=
[\widehat{\mat{K}}_{l-1,c},\widehat{\mat{V}}_{l-1,c}]
\mat{W}_{\mathrm{b},l}^{\mathrm{K}}
+\ones\bigl(\vect{b}_{\mathrm{b},l}^{\mathrm{K}}\bigr)^\top,
\label{eq:diag_base_k}\\
\mat{X}_{l,c}^{\mathrm{V}}
&=
[\widehat{\mat{K}}_{l,c},
 \widehat{\mat{K}}_{l-1,c},
 \widehat{\mat{V}}_{l-1,c}]
\mat{W}_{\mathrm{b},l}^{\mathrm{V}}
+\ones\bigl(\vect{b}_{\mathrm{b},l}^{\mathrm{V}}\bigr)^\top,
\label{eq:diag_base_v}
\end{align}
where
\(\mat{X}_{l,c}^{\mathrm{K}}\) and
\(\mat{X}_{l,c}^{\mathrm{V}}\)
denote the WBT predictions.
During encoding, WBT predictions are also generated from reconstructed
KV states rather than full-precision states, so that the encoder follows
the same prediction process as the decoder.

The remaining WBT prediction error varies across chunks due to
the activation-dependent component and recursive reconstruction
errors, motivating the following chunk-level correction.

\subsection{Chunk-Level Correction}
\label{subsec:chunk_correction}

CLC adapts the fixed WBT predictions to activation-dependent variations in each chunk. It decomposes the WBT prediction error into a structured channel-wise diagonal affine correction, denoted by
\(\op{DiagAffine}\), and a remaining residual handled by a backend quantizer.

\paragraph{Correction structure.}

Previous work shows that linear models can capture sufficient
adjacent-layer KV dependencies for KV cache prediction~\cite{shutova2025cache}.
We therefore examine the trade-off between WBT prediction error
reduction and side-information cost for different linear correction
structures. Side information includes correction parameters and,
when needed, source-channel indices.
Figure~\ref{fig:ccm_design}(a) shows that using more source channels
improves fitting capacity but rapidly reduces correction efficiency,
measured as the reduction in WBT prediction error per side-information bit.

Within the single-source setting, Figure~\ref{fig:ccm_design}(b)
compares the target channel with a per-chunk oracle source selected
to maximize residual reduction.
The target channel approaches the oracle performance without requiring
source indices.
Figure~\ref{fig:ccm_design}(c) further shows that combining scale and
bias consistently reduces more residual error than either component
alone. CLC therefore uses a channel-wise diagonal affine correction.

\paragraph{Chunk-wise diagonal affine correction.}

Before KV compression, full-precision target states
\(\mat{Y}_{l,c}^{\mathrm{K}}=\mat{K}_{l,c}\) and
\(\mat{Y}_{l,c}^{\mathrm{V}}=\mat{V}_{l,c}\)
are available during inference.
Given the WBT predictions in Eqs.~\eqref{eq:diag_base_k} and~\eqref{eq:diag_base_v}, CLC fits a separate scale and bias to each target channel. For
\(\chi\in\{\mathrm{K},\mathrm{V}\}\),
\begin{equation}
\mat{Y}_{l,c}^{\chi}
\approx
\mat{X}_{l,c}^{\chi}
\op{Diag}\!\bigl(\vect{a}_{l,c}^{\chi}\bigr)
+
\ones\bigl(\vect{b}_{l,c}^{\chi}\bigr)^\top,
\quad
\vect{a}_{l,c}^{\chi},
\vect{b}_{l,c}^{\chi}
\in\mathbb{R}^{d_{\mathrm{kv}}},
\label{eq:diag_correction}
\end{equation}
where the parameters are obtained through independent channel-wise least-squares problems:
\begin{align}
(a_j^\star,b_j^\star)
=
\operatorname*{arg\,min}_{a,b}
\left\|
\vect{y}_j-a\vect{x}_j-b\ones
\right\|_2^2,
\label{eq:diag_ls_objective}
\end{align}
with
\(\vect{x}_j=\mat{X}_{l,c}^{\chi}[:,j]\) and
\(\vect{y}_j=\mat{Y}_{l,c}^{\chi}[:,j]\).
The closed-form solution is provided in the
extended version of this paper.

Each affine vector is independently quantized using group-wise asymmetric min--max quantization with bitwidth \(q_{\mathrm{side}}\) and group size \(G_{\mathrm{side}}\). For each group, one scale and one minimum are stored using \(b_{\mathrm{meta}}\) bits. The average side-information overhead per cached Key or Value element is
\begin{align}
\bar q_{\mathrm{side}}^{\mathrm{K}}
=
\bar q_{\mathrm{side}}^{\mathrm{V}}
&=
\frac{2q_{\mathrm{side}}}{T_c}
+
\frac{4b_{\mathrm{meta}}}{d_{\mathrm{kv}}T_c}
\left\lceil
\frac{d_{\mathrm{kv}}}{G_{\mathrm{side}}}
\right\rceil
\quad\text{bits/element},
\label{eq:diag_side_overhead_single}
\end{align}
where the two terms correspond to the quantized affine parameters and their quantization metadata. Figure~\ref{fig:side_information}(a) shows that INT4 preserves nearly all of the correction gain. We therefore use
\(q_{\mathrm{side}}=4\),
\(G_{\mathrm{side}}=64\), and
\(b_{\mathrm{meta}}=16\).
For
\(T_c=64\) and
\(d_{\mathrm{kv}}=1024\),
the resulting overhead is
\(0.140625\) bits per cached element.

Let
\(\mathrm{C}_{\mathrm{side}}\) and
\(\mathrm{D}_{\mathrm{side}}\)
denote the encoder and decoder for side information. For
\(\chi\in\{\mathrm{K},\mathrm{V}\}\),
\begin{align}
\bar{\vect{a}}_{l,c}^{\chi}
&=
\mathrm{C}_{\mathrm{side}}
\bigl(\vect{a}_{l,c}^{\chi}\bigr),
&
\widetilde{\vect{a}}_{l,c}^{\chi}
&=
\mathrm{D}_{\mathrm{side}}
\bigl(\bar{\vect{a}}_{l,c}^{\chi}\bigr),
\label{eq:diag_quant_scale}\\
\bar{\vect{b}}_{l,c}^{\chi}
&=
\mathrm{C}_{\mathrm{side}}
\bigl(\vect{b}_{l,c}^{\chi}\bigr),
&
\widetilde{\vect{b}}_{l,c}^{\chi}
&=
\mathrm{D}_{\mathrm{side}}
\bigl(\bar{\vect{b}}_{l,c}^{\chi}\bigr).
\label{eq:diag_quant_bias}
\end{align}
Applying the quantized affine parameters gives
\begin{align}
\widetilde{\mat{Y}}_{l,c}^{\chi}
=
\mat{X}_{l,c}^{\chi}
\op{Diag}\!\bigl(\widetilde{\vect{a}}_{l,c}^{\chi}\bigr)
+
\ones
\bigl(\widetilde{\vect{b}}_{l,c}^{\chi}\bigr)^\top.
\label{eq:diag_effective_transform}
\end{align}

\paragraph{Residual compression.}

Let
\(\mathrm{C}_{\mathrm{res}}\) and
\(\mathrm{D}_{\mathrm{res}}\)
denote a residual quantizer and dequantizer that are independent of the CLC design. For
\(\chi\in\{\mathrm{K},\mathrm{V}\}\),
the residual, its compressed code, and the reconstructed state are
\begin{align}
\mat{R}_{l,c}^{\chi}
&=
\mat{Y}_{l,c}^{\chi}
-
\widetilde{\mat{Y}}_{l,c}^{\chi},
\label{eq:diag_residual}\\
\bar{\mat{R}}_{l,c}^{\chi}
&=
\mathrm{C}_{\mathrm{res}}
\bigl(\mat{R}_{l,c}^{\chi}\bigr),
\label{eq:diag_residual_code}\\
\widehat{\mat{Y}}_{l,c}^{\chi}
&=
\widetilde{\mat{Y}}_{l,c}^{\chi}
+
\mathrm{D}_{\mathrm{res}}
\bigl(\bar{\mat{R}}_{l,c}^{\chi}\bigr).
\label{eq:diag_reconstruction}
\end{align}

Figure~\ref{fig:side_information}(b) compares CLC with quantizer-only compression under the same total storage budget. CLC achieves lower reconstruction error by assigning part of the budget to the affine correction and using the remaining budget to quantize the less structured residual.

\subsection{Codec and Inference}
\label{subsec:codec_inference}

Figure~\ref{fig:prismcache_overview} summarizes the complete \method codec.
Before inference, the weight-derived parameters of WBT are computed from
the model weights and remain fixed.
During KV cache compression, the KV cache of the first layer (layer 0)
is used as the reconstruction anchor and is either retained
in full precision or compressed by the residual quantizer.
For each subsequent layer, WBT generates predictions from the
reconstructed KV states of the previous layer, and CLC encodes
the remaining prediction error using quantized affine corrections
and residual compression.
Within each layer, Key states are encoded and reconstructed first,
and the reconstructed Key states are additionally used for Value prediction.

During encoding, full-precision KV states are available as targets for
fitting the CLC parameters. After quantizing the correction parameters,
the remaining residual is compressed, and the encoder reconstructs the
KV states from the compressed representation. These reconstructed states
are used as inputs for encoding subsequent layers.

During decoding, KV states are recursively reconstructed layer by layer
using the stored chunk-level codes and previously reconstructed states.
Therefore, encoding and decoding follow the same recursive reconstruction
procedure.
Detailed encoding and decoding algorithms are provided in the
extended version of this paper.

\section{Experiments}
\label{sec:experiments}
\begin{table*}[t]
\centering
\small
\setlength{\tabcolsep}{3.8pt}
\begin{tabular}{l c ccccc ccccc}
\toprule
\multirow{2}{*}{Method}
&
\multirow{2}{*}{\begin{tabular}[c]{@{}c@{}}Nominal\\KV bits\end{tabular}}
&
\multicolumn{5}{c}{WikiText-2 PPL $\downarrow$}
&
\multicolumn{5}{c}{LongBench Avg. $\uparrow$}
\\
\cmidrule(lr){3-7}
\cmidrule(lr){8-12}
&
&
L3-1B & L3-3B & L3-8B & Q2.5-3B & Q2.5-7B
&
L3-1B & L3-3B & L3-8B & Q2.5-3B & Q2.5-7B
\\
\midrule
Full Cache & 16 & 8.66 & 6.98 & 5.61 & 7.14 & 6.13 & 
            30.86 & 44.57 & 48.12 & 38.87 & 46.74 \\
\midrule
KIVI & 2 & 9.63 & 7.30 & \underline{5.77} & 7.45 & \underline{6.28} & 
            28.23 & 43.01 & 47.35 & 36.78 & 45.52 \\

TurboQuant & 2 & 133.57 & 8.58 & 6.86 & 9.81 & 9.02 & 
            13.30 & 38.93 & 44.67 & 32.73 & 40.72 \\

AQUA-KV(HIGGS) & 2 & 10.03 & \textbf{7.03} & \textbf{5.73} & \textbf{7.20} & \textbf{6.17} & 
            \textbf{30.07} & \underline{43.37} & \underline{47.86} & \textbf{38.41} & \textbf{46.67} \\

\method{}(HIGGS) & 2 & \underline{9.59} & \underline{7.06} & \textbf{5.73} & \underline{7.21} & 6.48 & 
            29.14 & 43.52 & 47.50 & \underline{37.94} & \underline{46.39} \\

\method{}(TurboQuant$_{\mathrm{prod}}$) & 2 & 10.07 & 7.58 & 5.88 & 7.22 & 6.61 & 
            \underline{29.71} & \textbf{43.67} & \textbf{48.01} & 37.31 & 45.79 \\
\method{}(TurboQuant$_{\mathrm{mse}}$) & 2 & \textbf{9.41} & 7.07 & \textbf{5.73} & 7.23 & 6.44 & 
            29.37 & 43.27 & 47.43 & 37.87 & 45.93 \\

\midrule

AsymKV & 1.5 & 50.25 & 10.90 & 6.98 & 10.25 & 7.43 & 
        19.62 & 35.11 & 42.51 & 29.57 & 41.92 \\

AQUA-KV(HIGGS) & 1.5 & \textbf{10.20} & \textbf{7.19} & \underline{5.86} & \textbf{7.33} & \underline{6.81} & 
                \textbf{28.27} & \textbf{41.93} & \textbf{46.76} & \textbf{37.61} & \textbf{45.47} \\

\method{}(HIGGS) & 1.5 & \underline{10.27} & \underline{7.23} & \textbf{5.85} & \underline{7.34} & \textbf{6.60} & 
                    \underline{27.66} & \underline{41.58} & \underline{46.45} & \underline{37.25} & \underline{45.32} \\

\midrule

XQuant & 1.38 & 34.14 & 11.47 & 9.74 & 14.18 & 13.38 & 
        \underline{22.71} & \textbf{38.18} & \textbf{43.74} & 21.83 & 35.10 \\

AQUA-KV(HIGGS) & 1 & \textbf{11.88} & \textbf{7.71} & \textbf{6.25} & \textbf{7.98} & 7.27 & 
                \textbf{24.05} & \underline{34.44} & \underline{43.17} & \textbf{33.36} & \textbf{42.43} \\

\method{}(HIGGS) & 1 & 12.53 & 7.86 & \underline{6.28} & \underline{7.99} & \textbf{7.13} & 
                    22.10 & 34.10 & 40.37 & \underline{32.24} & 39.87 \\

\method{}(TurboQuant$_{\mathrm{mse}}$) & 1 & \underline{12.48} & \underline{7.84} & 6.30 & 8.12 & \underline{7.14} & 
                21.76 & 33.65 & 40.00 & 31.00 & \underline{40.29} \\

\bottomrule
\end{tabular}
\caption{
Quality comparison of representative KV cache compression methods under different compression regimes.
WikiText-2 perplexity is evaluated on the corresponding base models,
while LongBench reports the average score on the corresponding
instruction-tuned models.
}
\label{tab:main_results}
\end{table*}

\subsection{Experimental Setup}
\label{subsec:exp_setup}

\paragraph{Models and Tasks.}
We evaluate Llama-3.2-1B, Llama-3.2-3B, and
Llama-3.1-8B~\cite{grattafiori2024llama}, together with
Qwen2.5-3B and Qwen2.5-7B~\cite{qwen2025qwen25technicalreport}.
We measure perplexity on WikiText-2~\cite{merity2017pointer}
using base models with non-overlapping 8192-token sequences.
For LongBench~\cite{bai2024longbench}, we evaluate the corresponding
instruction-tuned models following the official protocol and report
the average score across all evaluated tasks.
Complete per-task results are provided in the extended version of this paper.

\paragraph{Baselines and Implementation.}
We compare \method{} with KIVI~\cite{liu2024kivi},
AQUA-KV~\cite{shutova2025cache}, AsymKV~\cite{tao2025asymkv},
XQuant~\cite{yang2025xquant}, and TurboQuant~\cite{zandieh2026turboquant}.
We evaluate \method{} with three residual quantizers:
HIGGS~\cite{malinovskii2025higgs},
TurboQuant$_{\mathrm{mse}}$~\cite{zandieh2026turboquant}, and
TurboQuant$_{\mathrm{prod}}$~\cite{zandieh2026turboquant},
using $T_c=64$ and INT4 side information by default.
Following AQUA-KV~\cite{shutova2025cache}, the layer-0 KV cache
is compressed to 4 bits for Llama models using the same residual
quantizer, while it is retained in full precision for Qwen models.
All compressed methods retain the first four attention-sink
tokens~\cite{xiao2024efficient} and the most recent 128 tokens
in full precision.
The nominal KV precision reported in
Table~\ref{tab:main_results}
follows the convention of each original method, with the evaluated
configurations representing comparable compression regimes for fair
quality comparison.
Additional implementation details are provided in the
extended version of this paper.

\subsection{Main Results}
\label{subsec:main_results}

\paragraph{Quality Evaluation.}
Table~\ref{tab:main_results} compares \method with representative KV cache compression methods. Compared with calibration-free direct-compression methods including KIVI, AsymKV, and TurboQuant, \method generally achieves better quality under aggressive low-bit settings. Compared with calibration-based methods including AQUA-KV and XQuant, \method achieves competitive accuracy while requiring neither calibration nor predictor training. Moreover, replacing HIGGS with TurboQuant$_{\mathrm{mse}}$ or TurboQuant$_{\mathrm{prod}}$ preserves competitive performance, demonstrating compatibility of the proposed framework with different residual quantizers.

\paragraph{Calibration-Distribution Shift.}
We fit AQUA-KV predictors separately on RedPajama~\cite{weber2024redpajama}
and mC4-zh~\cite{xue2021mt5} using Llama-3.1-8B
and cross-evaluate them on both domains ($32 \times 8192$ tokens each).
Under 2-bit HIGGS compression, we evaluate AQUA-KV and WBT+DiagAffine
using reconstructed KV states as predictor inputs and measure
prediction errors before residual quantization.
As shown in Table~\ref{tab:calibration_shift}, matching the calibration
and test distributions reduces AQUA-KV prediction errors on both domains.
Without offline calibration, WBT+DiagAffine achieves lower prediction
errors than mismatched AQUA-KV predictors on both domains.
Additional experimental details and results are provided in the
extended version of this paper.

\begin{table}[t]
    \centering
    \small
    \setlength{\tabcolsep}{3pt}
    \begin{tabular}{@{}lcc@{}}
        \toprule
        Method & RP Test & ZH Test \\
        \midrule
        AQUA-RP       & 0.0754/0.3642 & 0.0896/0.4217 \\
        AQUA-ZH       & 0.0835/0.3995 & 0.0430/0.1739 \\
        WBT+DiagAffine & 0.0766/0.3619 & 0.0703/0.3469 \\
        \bottomrule
    \end{tabular}
    \caption{
        Relative MSE ($\downarrow$) of Key/Value predictions
        averaged across layers under calibration-distribution shift.
        RP and ZH denote RedPajama and mC4-zh, respectively.
    }
    \label{tab:calibration_shift}
\end{table}

\begin{table}[t]
    \centering
    \small
    \setlength{\tabcolsep}{3pt}
    \begin{tabular}{@{}lccc@{}}
        \toprule
        Model
            & Time (s)
            & VRAM (GiB)
            & RAM (GiB) \\
        \midrule
        Llama-3.2-1B
            & 522.51/3.11
            & 1.25/0.57
            & 59.05/0.76 \\
        Llama-3.2-3B
            & 1220.04/9.31
            & 1.61/0.71
            & 114.42/1.15 \\
        Llama-3.1-8B
            & 1529/10.51
            & 2.19/0.75
            & 114.38/1.19 \\
        Qwen2.5-3B
            & 923.53/2.82
            & 1.47/0.52
            & 47.78/0.74 \\
        Qwen2.5-7B
            & 1053.24/4.17
            & 2.32/0.60
            & 87.39/0.82 \\
        Llama-3.1-70B
            & --/26.54
            & --/0.97
            & OOM/1.72 \\
        \bottomrule
    \end{tabular}
    \caption{Offline predictor acquisition costs: AQUA-KV vs.
    \method{}. Results are averaged over three runs where available.
    VRAM and RAM denote peak GPU and host memory usage.
    OOM denotes host memory exhaustion.}
    \label{tab:predictor_acquisition}
\end{table}

\begin{figure}[t]
    \centering
    \includegraphics[width=0.9\columnwidth]
        {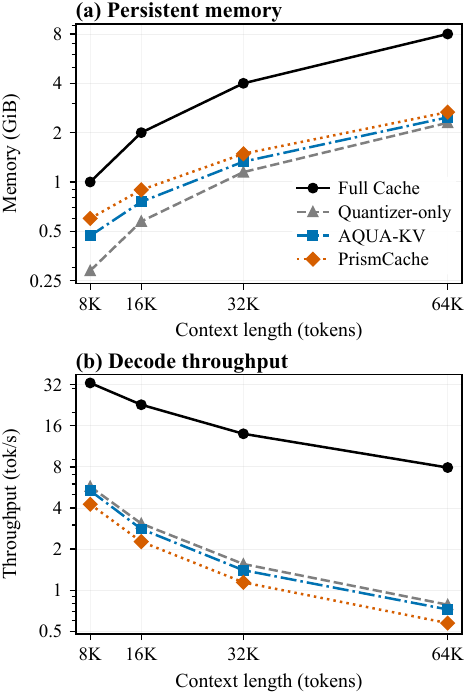}
    \caption{
        System efficiency on Llama-3.1-8B with an NVIDIA H20
        GPU and batch size 1 across context lengths from 8K to 64K.
        \textbf{(a)} Total persistent cache-related memory, including
        compressed KV payloads, retained full-precision states,
        method-specific side information, metadata, and predictor
        parameters.
        \textbf{(b)} Decode throughput measured after prompt
        prefilling.
        Both vertical axes use logarithmic scales.
        All compressed methods use the same 2-bit HIGGS quantizer.
    }
    \label{fig:system-evaluation}
\end{figure}
\paragraph{System Evaluation.}
Table~\ref{tab:predictor_acquisition} compares offline predictor
acquisition costs on an RTX 4090 with 128 GB of host RAM,
using the official AQUA-KV implementation as the baseline.
WBT acquisition is 131--327$\times$ faster than AQUA-KV
predictor fitting while requiring substantially less memory.
Notably, for Llama-3.1-70B, WBT acquisition succeeds where
the official AQUA-KV implementation encounters host-memory OOM.

As shown in Figure~\ref{fig:system-evaluation}, although \method{}
introduces additional side information and larger predictors, its
persistent memory remains comparable to AQUA-KV across all evaluated
context lengths.
In terms of decode throughput, runtime is largely dominated by the
residual compression quantizer, while the lightweight DiagAffine
correction in CLC contributes only marginally to overhead compared
with AQUA-KV.
Overall, \method{} achieves substantial savings in offline predictor
acquisition at the cost of limited additional online overhead.
Additional implementation details are provided in the extended
version of this paper.

\subsection{Analysis and Ablations}
\label{subsec:analysis}

\begin{table}[t]
\centering
\small
\setlength{\tabcolsep}{4pt}
\begin{tabular}{llcc}
\toprule
Backend &
Variant &
PPL$\downarrow$ &
LB Avg.$\uparrow$
\\
\midrule
HIGGS
&
Quantizer-only
&
17.60
&
12.36
\\
HIGGS
&
WBT + Quantizer
&
9.73
&
27.83
\\
HIGGS
&
Identity Predictor + CLC
&
9.58
&
22.99
\\
HIGGS
&
\method
&
\textbf{7.86}
&
\textbf{34.10}
\\
\midrule
TurboQuant$_{\mathrm{mse}}$
&
Quantizer-only
&
22.34
&
9.1
\\
TurboQuant$_{\mathrm{mse}}$
&
WBT + Quantizer
&
9.87
&
27.98
\\
TurboQuant$_{\mathrm{mse}}$
&
Identity Predictor + CLC
&
9.76
&
22.36
\\
TurboQuant$_{\mathrm{mse}}$
&
\method
&
\textbf{7.84}
&
\textbf{33.65}
\\
\bottomrule
\end{tabular}
\caption{
Ablation study of WBT and DiagAffine correction on Llama-3.2-3B with
different 1-bit residual quantization backends.
}

\label{tab:component_ablation}
\end{table}

\paragraph{Component Ablation.}
Table~\ref{tab:component_ablation} evaluates WBT and DiagAffine under
different residual quantizers.
Adding WBT substantially improves over Quantizer-only, demonstrating the
effectiveness of weight-derived adjacent-layer prediction.
Replacing WBT with an identity predictor while retaining CLC improves over
Quantizer-only but remains inferior to the full method, showing that CLC
complements rather than replaces WBT.
Combining WBT and CLC achieves the best performance across both HIGGS and
TurboQuant$_{\mathrm{mse}}$, validating the effectiveness of the full
framework.

\begin{table}[t]
\centering
\small
\setlength{\tabcolsep}{8pt}
\begin{tabular}{cccc}
\toprule
$T_c$ &
\begin{tabular}[c]{@{}c@{}}
Side Info\\
(bits/element)
\end{tabular}
&
PPL$\downarrow$ &
LB Avg.$\uparrow$
\\
\midrule
32
&
0.28
&
7.76
&
35.13
\\
64
&
0.14
&
7.86
&
34.10
\\
128
&
0.07
&
7.94
&
34.01
\\
256
&
0.04
&
7.95
&
33.81
\\
\bottomrule
\end{tabular}
\caption{
Sensitivity of \method to chunk size and DiagAffine side-information
overhead on Llama-3.2-3B with HIGGS 1-bit residual quantization.
Unless otherwise specified, all other configurations remain unchanged.
}
\label{tab:chunk_size}
\end{table}

\paragraph{Chunk-size Sensitivity.}
Table~\ref{tab:chunk_size} studies the impact of chunk size on CLC.
Smaller chunks improve quality through better local adaptation, while
larger chunks reduce DiagAffine side-information overhead with minor
degradation. We choose \(T_c=64\) as the default setting considering the
trade-off between quality and overhead.

\section{Conclusion}
\label{sec:conclusion}

In this paper, we show that the exact dependency between adjacent-layer
KV caches can be decomposed into a weight-derived static mapping and
an activation-dependent dynamic mapping.
Based on this insight, we propose \method, a training-free predictive
KV cache compression framework.
WBT derives fixed adjacent-layer KV predictors directly from model
weights, while CLC adapts WBT predictions to activation-dependent
variations through chunk-level diagonal affine corrections and
residual compression.
Experiments show that \method generally outperforms representative
calibration-free baselines under extremely low-bit settings while
achieving performance competitive with calibration-based baselines.
Ablation studies validate the complementary contributions of WBT and CLC.
System evaluations show that \method achieves substantial savings
in offline predictor acquisition at the cost of limited additional
online overhead.
Overall, \method offers a practical alternative when offline
calibration is costly or calibration and inference distributions
differ.

\bibliography{references}

\newpage
\appendix
\section{Additional Theoretical Details}
\label{app:theoretical_findings_details}

\subsection{Proofs of Theorems}

\label{app:wbt_derivation}

Throughout these proofs, \((\cdot)^+\) denotes the exact
Moore--Penrose pseudoinverse, as in the main text. The identities
hold for full-precision KV states.

\begin{proof}[Proof of Theorem~\ref{theorem:key}]
We start from the affine forms of the Key and Value states:
\begin{equation}
	\label{eq:app_key_affine}
	\mat{K}_{l,c}=\mat{Z}_{l,c}\mat{W}_{\mathrm{K}}^{l\top}+\ones\bigl(\vect{b}_{\mathrm{K}}^l\bigr)^\top,
\end{equation}
\begin{equation}
	\label{eq:app_value_affine}
	\mat{V}_{l,c}=\mat{Z}_{l,c}\mat{W}_{\mathrm{V}}^{l\top}+\ones\bigl(\vect{b}_{\mathrm{V}}^l\bigr)^\top.
\end{equation}

Applying Eq.~\eqref{eq:app_key_affine} to layer \(l-1\) gives
\begin{equation}
	\label{eq:app_key_affine_prev}
	\mat{K}_{l-1,c}
	=
	\mat{Z}_{l-1,c}\mat{W}_{\mathrm{K}}^{(l-1)\top}
	+\ones\bigl(\vect{b}_{\mathrm{K}}^{l-1}\bigr)^\top.
\end{equation}
Combining Eqs.~\eqref{eq:app_key_affine} and~\eqref{eq:app_key_affine_prev}
and rearranging terms gives
\begin{equation}
	\label{eq:app_key_adjacent_identity}
	\begin{aligned}
		\mat{K}_{l,c}
		 & =
		\mat{K}_{l-1,c}
		+\mat{Z}_{l-1,c}\!\left(\mat{W}_{\mathrm{K}}^{l\top}-\mat{W}_{\mathrm{K}}^{(l-1)\top}\right) \\
		 & \quad+\ones\left(\bigl(\vect{b}_{\mathrm{K}}^l\bigr)^\top-\bigl(\vect{b}_{\mathrm{K}}^{l-1}\bigr)^\top\right) \\
		 & \quad+(\mat{Z}_{l,c}-\mat{Z}_{l-1,c})\mat{W}_{\mathrm{K}}^{l\top}.
	\end{aligned}
\end{equation}

Next define
\begin{align}
	\mat{A}_{l-1} = [\mat{W}_{\mathrm{K}}^{(l-1)\top},\,\mat{W}_{\mathrm{V}}^{(l-1)\top}]
	\in\mathbb{R}^{d_{\mathrm{m}}\times 2d_{\mathrm{kv}}}.
	\label{eq:app_define_A}
\end{align}

From Eqs.~\eqref{eq:app_key_affine} and ~\eqref{eq:app_value_affine} at layer \(l-1\),
\begin{align}
	\mat{K}_{l-1,c}-\ones\bigl(\vect{b}_{\mathrm{K}}^{l-1}\bigr)^\top&=\mat{Z}_{l-1,c}\mat{W}_{\mathrm{K}}^{(l-1)\top},
	\label{eq:app_prev_key_centered}
    \\
	\mat{V}_{l-1,c}-\ones\bigl(\vect{b}_{\mathrm{V}}^{l-1}\bigr)^\top&=\mat{Z}_{l-1,c}\mat{W}_{\mathrm{V}}^{(l-1)\top}.
	\label{eq:app_prev_value_centered}
\end{align}
Concatenating them along the channel dimension gives
\begin{align}
	[\mat{K}_{l-1,c}-\ones\bigl(\vect{b}_{\mathrm{K}}^{l-1}\bigr)^\top,\,
	\mat{V}_{l-1,c}-\ones\bigl(\vect{b}_{\mathrm{V}}^{l-1}\bigr)^\top]
	=
	\mat{Z}_{l-1,c}\mat{A}_{l-1}.
	\label{eq:app_prev_kv_concat}
\end{align}

Applying the pseudoinverse yields the standard decomposition
\begin{equation}
	\label{eq:app_z_prev_main}
	\begin{aligned}
		\mat{Z}_{l-1,c}
		&=
		[\mat{K}_{l-1,c}-\ones\bigl(\vect{b}_{\mathrm{K}}^{l-1}\bigr)^\top,\;
		\mat{V}_{l-1,c}-\ones\bigl(\vect{b}_{\mathrm{V}}^{l-1}\bigr)^\top]\mat{A}_{l-1}^{+} \\
		&\quad
		+\mat{Z}_{l-1,c}(\Id-\mat{A}_{l-1}\mat{A}_{l-1}^{+}).
	\end{aligned}
\end{equation}

Substituting Eq.~\eqref{eq:app_z_prev_main} into
Eq.~\eqref{eq:app_key_adjacent_identity}, we obtain

\begin{equation}
\label{eq:app_key_expand_1}
\begin{aligned}
\mat{K}_{l,c}
&=
\mat{K}_{l-1,c}
\\
&\quad+
[\mat{K}_{l-1,c}-\ones(\vect{b}_{\mathrm{K}}^{l-1})^\top,\;
\mat{V}_{l-1,c}-\ones(\vect{b}_{\mathrm{V}}^{l-1})^\top]
\mat{A}_{l-1}^{+}
\\
&\quad\cdot
\left(
\mat{W}_{\mathrm{K}}^{l\top}
-\mat{W}_{\mathrm{K}}^{(l-1)\top}
\right)
\\
&\quad+
\mat{Z}_{l-1,c}
(\Id-\mat{A}_{l-1}\mat{A}_{l-1}^{+})
\left(
\mat{W}_{\mathrm{K}}^{l\top}
-\mat{W}_{\mathrm{K}}^{(l-1)\top}
\right)
\\
&\quad+
\ones\left(
(\vect{b}_{\mathrm{K}}^l)^\top
-(\vect{b}_{\mathrm{K}}^{l-1})^\top
\right)
+(\mat{Z}_{l,c}-\mat{Z}_{l-1,c})
\mat{W}_{\mathrm{K}}^{l\top}.
\end{aligned}
\end{equation}

Since
\begin{align}
	(\Id-\mat{A}_{l-1}\mat{A}_{l-1}^{+})\mat{A}_{l-1}=\mat{0},
	\label{eq:app_projector_annihilates_A}
\end{align}
we have
\begin{align}
	(\Id-\mat{A}_{l-1}\mat{A}_{l-1}^{+})\mat{W}_{\mathrm{K}}^{(l-1)\top}=\mat{0}
	\label{eq:app_projector_annihilates_prev_key}
\end{align}
because \(\mat{W}_{\mathrm{K}}^{(l-1)\top}\) is contained in the columns of \(\mat{A}_{l-1}\).
Therefore,
\begin{equation}
\label{eq:app_key_projector_simplification}
\begin{aligned}
&\mat{Z}_{l-1,c}
(\Id-\mat{A}_{l-1}\mat{A}_{l-1}^{+})
\left(
\mat{W}_{\mathrm{K}}^{l\top}
-\mat{W}_{\mathrm{K}}^{(l-1)\top}
\right)
\\
&\qquad=
\mat{Z}_{l-1,c}
(\Id-\mat{A}_{l-1}\mat{A}_{l-1}^{+})
\mat{W}_{\mathrm{K}}^{l\top}.
\end{aligned}
\end{equation}

Using this relation and expanding the concatenated term in
Eq.~\eqref{eq:app_key_expand_1} gives
\begin{equation}
	\label{eq:app_key_expand_2}
	\begin{aligned}
		\mat{K}_{l,c}
		&=
		\mat{K}_{l-1,c}
		\\
		&\quad+
		[\mat{K}_{l-1,c},\mat{V}_{l-1,c}]
		\mat{A}_{l-1}^{+}\!
		\left(
		\mat{W}_{\mathrm{K}}^{l\top}
		-\mat{W}_{\mathrm{K}}^{(l-1)\top}
		\right)
		\\
		&\quad-
		[\ones\bigl(\vect{b}_{\mathrm{K}}^{l-1}\bigr)^\top,
		\ones\bigl(\vect{b}_{\mathrm{V}}^{l-1}\bigr)^\top]
		\mat{A}_{l-1}^{+}\!
		\left(
		\mat{W}_{\mathrm{K}}^{l\top}
		-\mat{W}_{\mathrm{K}}^{(l-1)\top}
		\right)
		\\
		&\quad+
		\ones\left(
		\bigl(\vect{b}_{\mathrm{K}}^l\bigr)^\top
		-\bigl(\vect{b}_{\mathrm{K}}^{l-1}\bigr)^\top
		\right)
		\\
		&\quad+
		\mat{Z}_{l-1,c}
		(\Id-\mat{A}_{l-1}\mat{A}_{l-1}^{+})
		\mat{W}_{\mathrm{K}}^{l\top}
		\\
		&\quad+
		(\mat{Z}_{l,c}-\mat{Z}_{l-1,c})
		\mat{W}_{\mathrm{K}}^{l\top}.
	\end{aligned}
\end{equation}

Now define
\begin{equation}
	\label{eq:app_key_wbase}
	\mat{W}_{\mathrm{b},l}^{\mathrm{K}}
	=
	\begin{bmatrix}
		\Id \\
		\mat{0}
	\end{bmatrix}
	+
	\mat{A}_{l-1}^{+}\!\left(\mat{W}_{\mathrm{K}}^{l\top}-\mat{W}_{\mathrm{K}}^{(l-1)\top}\right),
\end{equation}
so that
\begin{equation}
\label{eq:app_key_wbase_identity}
\begin{aligned}
&[\mat{K}_{l-1,c},\mat{V}_{l-1,c}]
\mat{W}_{\mathrm{b},l}^{\mathrm{K}}
\\
&\quad=
\mat{K}_{l-1,c}
+[\mat{K}_{l-1,c},\mat{V}_{l-1,c}]
\mat{A}_{l-1}^{+}\!
\left(
\mat{W}_{\mathrm{K}}^{l\top}
-\mat{W}_{\mathrm{K}}^{(l-1)\top}
\right).
\end{aligned}
\end{equation}

Also define
\begin{equation}
	\label{eq:app_key_bbase}
	\bigl(\vect{b}_{\mathrm{b},l}^{\mathrm{K}}\bigr)^\top
	=
	\bigl(\vect{b}_{\mathrm{K}}^l\bigr)^\top-
	\bigl[
	\bigl(\vect{b}_{\mathrm{K}}^{l-1}\bigr)^\top,
	\bigl(\vect{b}_{\mathrm{V}}^{l-1}\bigr)^\top
	\bigr]\mat{W}_{\mathrm{b},l}^{\mathrm{K}}.
\end{equation}
Since
\begin{equation}
	\label{eq:app_key_bias_wbase_identity}
	\begin{aligned}
		\bigl[
		\bigl(\vect{b}_{\mathrm{K}}^{l-1}\bigr)^\top,
		\bigl(\vect{b}_{\mathrm{V}}^{l-1}\bigr)^\top
		\bigr]
		\mat{W}_{\mathrm{b},l}^{\mathrm{K}}
		&=
		\bigl(\vect{b}_{\mathrm{K}}^{l-1}\bigr)^\top
		\\
		&\quad+
		\bigl[
		\bigl(\vect{b}_{\mathrm{K}}^{l-1}\bigr)^\top,
		\bigl(\vect{b}_{\mathrm{V}}^{l-1}\bigr)^\top
		\bigr]
		\mat{A}_{l-1}^{+}
		\\
		&\qquad\cdot
		\left(
		\mat{W}_{\mathrm{K}}^{l\top}
		-\mat{W}_{\mathrm{K}}^{(l-1)\top}
		\right).
	\end{aligned}
\end{equation}

we have
\begin{equation}
\label{eq:app_key_bias_expanded}
\begin{aligned}
\bigl(\vect{b}_{\mathrm{b},l}^{\mathrm{K}}\bigr)^\top
&=
\bigl(\vect{b}_{\mathrm{K}}^l\bigr)^\top
-\bigl(\vect{b}_{\mathrm{K}}^{l-1}\bigr)^\top
\\
&\quad-
\bigl[
\bigl(\vect{b}_{\mathrm{K}}^{l-1}\bigr)^\top,
\bigl(\vect{b}_{\mathrm{V}}^{l-1}\bigr)^\top
\bigr]
\\
&\qquad
\mat{A}_{l-1}^{+}
\left(
\mat{W}_{\mathrm{K}}^{l\top}
-\mat{W}_{\mathrm{K}}^{(l-1)\top}
\right).
\end{aligned}
\end{equation}

Substituting these definitions into Eq.~\eqref{eq:app_key_expand_2} yields
\begin{equation}
	\label{eq:app_key_final}
	\mat{K}_{l,c}
	=
	[\mat{K}_{l-1,c},\mat{V}_{l-1,c}]\mat{W}_{\mathrm{b},l}^{\mathrm{K}}
	+\ones\bigl(\vect{b}_{\mathrm{b},l}^{\mathrm{K}}\bigr)^\top
	+\mat{U}_{l,c}^{\mathrm{K}},
\end{equation}
where
\begin{equation}
	\label{eq:app_key_u}
	\mat{U}_{l,c}^{\mathrm{K}}
	=
	\mat{Z}_{l-1,c}(\Id-\mat{A}_{l-1}\mat{A}_{l-1}^{+})\mat{W}_{\mathrm{K}}^{l\top}
	+
	(\mat{Z}_{l,c}-\mat{Z}_{l-1,c})\mat{W}_{\mathrm{K}}^{l\top}.
\end{equation}
\end{proof}

\begin{proof}[Proof of Theorem~\ref{theorem:value}]

For the Value path, we additionally condition on the current-layer Key
\(\mat{K}_{l,c}\). Starting from Eq.~\eqref{eq:app_key_affine},
\begin{equation}
	\mat{K}_{l,c}-\ones\bigl(\vect{b}_{\mathrm{K}}^l\bigr)^\top=\mat{Z}_{l,c}\mat{W}_{\mathrm{K}}^{l\top}.
	\label{eq:app_current_key_centered}
\end{equation}
Applying the pseudoinverse of \(\mat{W}_{\mathrm{K}}^{l\top}\) gives
\begin{equation}
	\label{eq:app_z_from_k_main}
	\begin{aligned}
		\mat{Z}_{l,c}
		&=
		(\mat{K}_{l,c}-\ones\bigl(\vect{b}_{\mathrm{K}}^l\bigr)^\top)
		(\mat{W}_{\mathrm{K}}^{l\top})^{+}
		\\
		&\quad+
		\mat{Z}_{l,c}\!
		\left(
		\Id-\mat{W}_{\mathrm{K}}^{l\top}
		(\mat{W}_{\mathrm{K}}^{l\top})^{+}
		\right).
	\end{aligned}
\end{equation}

Substituting Eq.~\eqref{eq:app_z_from_k_main} into the Value affine form
Eq.~\eqref{eq:app_value_affine}, we obtain
\begin{equation}
	\label{eq:app_value_expand_1}
	\begin{aligned}
		\mat{V}_{l,c}
		&=
		(\mat{K}_{l,c}-\ones\bigl(\vect{b}_{\mathrm{K}}^l\bigr)^\top)
		(\mat{W}_{\mathrm{K}}^{l\top})^{+}
		\mat{W}_{\mathrm{V}}^{l\top}
		\\
		&\quad+
		\mat{Z}_{l,c}\!
		\left(
		\Id-\mat{W}_{\mathrm{K}}^{l\top}
		(\mat{W}_{\mathrm{K}}^{l\top})^{+}
		\right)
		\mat{W}_{\mathrm{V}}^{l\top}
		\\
		&\quad+
		\ones\bigl(\vect{b}_{\mathrm{V}}^l\bigr)^\top.
	\end{aligned}
\end{equation}
Define
\begin{equation}
	\mat{P}_l = (\Id-\mat{W}_{\mathrm{K}}^{l\top}(\mat{W}_{\mathrm{K}}^{l\top})^{+})\mat{W}_{\mathrm{V}}^{l\top}.
	\label{eq:app_define_P}
\end{equation}
Then Eq.~\eqref{eq:app_value_expand_1} becomes
\begin{equation}
	\label{eq:app_value_expand_2}
	\mat{V}_{l,c}
	=
	(\mat{K}_{l,c}-\ones\bigl(\vect{b}_{\mathrm{K}}^l\bigr)^\top)(\mat{W}_{\mathrm{K}}^{l\top})^{+}\mat{W}_{\mathrm{V}}^{l\top}
	+\mat{Z}_{l,c}\mat{P}_l+\ones\bigl(\vect{b}_{\mathrm{V}}^l\bigr)^\top.
\end{equation}

Using
\begin{equation}
	\mat{Z}_{l,c}=\mat{Z}_{l-1,c}+(\mat{Z}_{l,c}-\mat{Z}_{l-1,c}),
	\label{eq:app_z_adjacent_decomposition}
\end{equation}
we have
\begin{equation}
	\label{eq:app_value_expand_3}
	\begin{aligned}
		\mat{V}_{l,c}
		&=
		(\mat{K}_{l,c}-\ones\bigl(\vect{b}_{\mathrm{K}}^l\bigr)^\top)
		(\mat{W}_{\mathrm{K}}^{l\top})^{+}
		\mat{W}_{\mathrm{V}}^{l\top}
		\\
		&\quad+
		\mat{Z}_{l-1,c}\mat{P}_l
		+(\mat{Z}_{l,c}-\mat{Z}_{l-1,c})\mat{P}_l
		\\
		&\quad+
		\ones\bigl(\vect{b}_{\mathrm{V}}^l\bigr)^\top.
	\end{aligned}
\end{equation}

Now substitute Eq.~\eqref{eq:app_z_prev_main} for \(\mat{Z}_{l-1,c}\):
\begin{equation}
	\label{eq:app_value_expand_4}
	\begin{aligned}
		\mat{V}_{l,c}
		&=
		(\mat{K}_{l,c}-\ones\bigl(\vect{b}_{\mathrm{K}}^l\bigr)^\top)
		(\mat{W}_{\mathrm{K}}^{l\top})^{+}
		\mat{W}_{\mathrm{V}}^{l\top}
		\\
		&\quad+
		[\mat{K}_{l-1,c}-\ones\bigl(\vect{b}_{\mathrm{K}}^{l-1}\bigr)^\top,\;
		\mat{V}_{l-1,c}-\ones\bigl(\vect{b}_{\mathrm{V}}^{l-1}\bigr)^\top]
		\\
		&\qquad\cdot
		\mat{A}_{l-1}^{+}\mat{P}_l
		\\
		&\quad+
		\mat{Z}_{l-1,c}
		(\Id-\mat{A}_{l-1}\mat{A}_{l-1}^{+})
		\mat{P}_l
		\\
		&\quad+
		(\mat{Z}_{l,c}-\mat{Z}_{l-1,c})\mat{P}_l
		+\ones\bigl(\vect{b}_{\mathrm{V}}^l\bigr)^\top.
	\end{aligned}
\end{equation}

Expanding terms gives
\begin{equation}
	\label{eq:app_value_expand_5}
	\begin{aligned}
		\mat{V}_{l,c}
		&=
		\mat{K}_{l,c}(\mat{W}_{\mathrm{K}}^{l\top})^{+}\mat{W}_{\mathrm{V}}^{l\top}
		+[\mat{K}_{l-1,c},\mat{V}_{l-1,c}]
		\mat{A}_{l-1}^{+}\mat{P}_l
		\\
		&\quad-
		\ones\bigl(\vect{b}_{\mathrm{K}}^l\bigr)^\top
		(\mat{W}_{\mathrm{K}}^{l\top})^{+}
		\mat{W}_{\mathrm{V}}^{l\top}
		\\
		&\quad-
		[\ones\bigl(\vect{b}_{\mathrm{K}}^{l-1}\bigr)^\top,
		\ones\bigl(\vect{b}_{\mathrm{V}}^{l-1}\bigr)^\top]
		\mat{A}_{l-1}^{+}\mat{P}_l
		+\ones\bigl(\vect{b}_{\mathrm{V}}^l\bigr)^\top
		\\
		&\quad+
		\mat{Z}_{l-1,c}
		(\Id-\mat{A}_{l-1}\mat{A}_{l-1}^{+})
		\mat{P}_l
		+(\mat{Z}_{l,c}-\mat{Z}_{l-1,c})
		\mat{P}_l.
	\end{aligned}
\end{equation}

Define
\begin{equation}
	\label{eq:app_value_wbase}
	\mat{W}_{\mathrm{b},l}^{\mathrm{V}}
	=
	\begin{bmatrix}
		(\mat{W}_{\mathrm{K}}^{l\top})^+ \mat{W}_{\mathrm{V}}^{l\top} \\
		\mat{A}_{l-1}^+ \mat{P}_l
	\end{bmatrix},
\end{equation}
so that
\begin{equation}
	\label{eq:app_value_wbase_identity}
	\begin{aligned}
		&[\mat{K}_{l,c},\mat{K}_{l-1,c},\mat{V}_{l-1,c}]
		\mat{W}_{\mathrm{b},l}^{\mathrm{V}}
		\\
		&\quad=
		\mat{K}_{l,c}
		(\mat{W}_{\mathrm{K}}^{l\top})^+
		\mat{W}_{\mathrm{V}}^{l\top}
		+
		[\mat{K}_{l-1,c},\mat{V}_{l-1,c}]
		\mat{A}_{l-1}^+
		\mat{P}_l.
	\end{aligned}
\end{equation}

Also define
\begin{equation}
	\label{eq:app_value_bbase}
	\begin{aligned}
		\bigl(\vect{b}_{\mathrm{b},l}^{\mathrm{V}}\bigr)^\top
		&=
		\bigl(\vect{b}_{\mathrm{V}}^l\bigr)^\top
		-
		\bigl(\vect{b}_{\mathrm{K}}^l\bigr)^\top
		(\mat{W}_{\mathrm{K}}^{l\top})^+
		\mat{W}_{\mathrm{V}}^{l\top}
		\\
		&\quad-
		\bigl[
		\bigl(\vect{b}_{\mathrm{K}}^{l-1}\bigr)^\top,
		\bigl(\vect{b}_{\mathrm{V}}^{l-1}\bigr)^\top
		\bigr]
		\mat{A}_{l-1}^+
		\mat{P}_l.
	\end{aligned}
\end{equation}
Then Eq.~\eqref{eq:app_value_expand_5} becomes
\begin{equation}
	\label{eq:app_value_final}
	\mat{V}_{l,c}
	=
	[\mat{K}_{l,c},\mat{K}_{l-1,c},\mat{V}_{l-1,c}]\mat{W}_{\mathrm{b},l}^{\mathrm{V}}
	+\ones\bigl(\vect{b}_{\mathrm{b},l}^{\mathrm{V}}\bigr)^\top
	+\mat{U}_{l,c}^{\mathrm{V}},
\end{equation}
where
\begin{equation}
	\label{eq:app_value_u}
	\mat{U}_{l,c}^{\mathrm{V}}
	=
	\mat{Z}_{l-1,c}(\Id-\mat{A}_{l-1}\mat{A}_{l-1}^{+})\mat{P}_l
	+
	(\mat{Z}_{l,c}-\mat{Z}_{l-1,c})\mat{P}_l.
\end{equation}

Eqs.~\eqref{eq:app_key_final} and~\eqref{eq:app_value_final}
establish the exact decompositions in the main text.
\end{proof}

\subsection{Truncated Pseudoinverses in WBT}
\label{app:truncated_pinv}

In our implementation, WBT computes pseudoinverses in FP32 using
\texttt{torch.linalg.pinv} with \texttt{rcond=0.1}.
For each matrix, singular values no greater than \(0.1\) times
its largest singular value are discarded, and the remaining singular
values are inverted to compute the truncated pseudoinverse.
This truncation is used for numerical stability.

\section{Additional \method Details}
\label{app:methodology_details}

\subsection{Closed-Form Solution for Channel-Wise Diagonal Affine Regression}
\label{app:diag_affine_closed_form}

This section derives the channel-wise least-squares solution in
Eq.~\eqref{eq:diag_ls_objective}.

For
\(\chi\in\{\mathrm{K},\mathrm{V}\}\),
the optimization problem is solved independently for each
channel \(j\):
\begin{align}
(a_j^\star,b_j^\star)
=
\operatorname*{arg\,min}_{a,b}
\left\|
\vect{y}_j-a\vect{x}_j-b\ones
\right\|_2^2,
\end{align}
where
\[
\vect{x}_j=\mat{X}_{l,c}^{\chi}[:,j],
\qquad
\vect{y}_j=\mat{Y}_{l,c}^{\chi}[:,j].
\]

Define the sample means
\begin{align}
\bar x_j
&=
\frac1{T_c}
\ones^\top\vect{x}_j,
\\
\bar y_j
&=
\frac1{T_c}
\ones^\top\vect{y}_j.
\end{align}

The centered cross-product and sum of squares are
\begin{align}
s_{xy,j}
&=
(\vect{x}_j-\bar x_j\ones)^\top
(\vect{y}_j-\bar y_j\ones),
\\
s_{xx,j}
&=
(\vect{x}_j-\bar x_j\ones)^\top
(\vect{x}_j-\bar x_j\ones).
\end{align}

For \(s_{xx,j}>0\), the least-squares solution is
\begin{align}
a_j^\star &= \frac{s_{xy,j}}{s_{xx,j}},\\
b_j^\star &= \bar y_j-a_j^\star\bar x_j.
\end{align}
When \(s_{xx,j}=0\), the input channel is constant and only the
combined offset \(a\bar x_j+b\) is identifiable. One least-squares
solution is \(a_j^\star=0\), \(b_j^\star=\bar y_j\).

For numerical stabilization, an optional ridge term
\(\varepsilon>0\) on the scale parameter yields the solution to
\[
\min_{a,b}
\|\vect{y}_j-a\vect{x}_j-b\ones\|_2^2+\varepsilon a^2,
\]
given by
\begin{align}
a_{j,\varepsilon}^\star
&=\frac{s_{xy,j}}{s_{xx,j}+\varepsilon},\\
b_{j,\varepsilon}^\star
&=\bar y_j-a_{j,\varepsilon}^\star\bar x_j.
\end{align}
Stacking the channel-wise solutions gives the affine parameter
vectors \(\vect{a}_{l,c}^{\chi}\) and
\(\vect{b}_{l,c}^{\chi}\) in Eq.~\eqref{eq:diag_correction}.
The fitted parameters are quantized and decoded before the residual
is computed, following Eqs.~\eqref{eq:diag_quant_scale}--\eqref{eq:diag_residual}.

\subsection{Encoding and Decoding Algorithms}
\label{app:codec_algorithms}

Algorithms~\ref{alg:prismcache_encode_chunk_main}
and~\ref{alg:prismcache_decode_chunk_main} detail the chunk-level
procedures in Section~\ref{subsec:codec_inference}.
The first layer (layer 0) serves as the reconstruction anchor.
For each subsequent layer, Key states are encoded and reconstructed
before Value states. The Value prediction uses the reconstructed
current-layer Key in addition to the reconstructed previous-layer
KV states.
\begin{algorithm}[tb]
\caption{\method EncodeChunk}
\label{alg:prismcache_encode_chunk_main}

\textnormal{Input}:
\(
(\mat{K}_{l,c},\mat{V}_{l,c});
\,
(\widehat{\mat{K}}_{l-1,c},
 \widehat{\mat{V}}_{l-1,c});
\,
l>0
\)

\textnormal{Output}:
\(
\{
(\bar{\vect{a}}_{l,c}^{\chi},
 \bar{\vect{b}}_{l,c}^{\chi},
 \bar{\mat{R}}_{l,c}^{\chi})
\}_{\chi\in\{\mathrm{K},\mathrm{V}\}};
\,
(\widehat{\mat{K}}_{l,c},
 \widehat{\mat{V}}_{l,c})
\)

\begin{algorithmic}[1]

\STATE \textnormal{\# Key}

\STATE Generate
\(\mat{X}_{l,c}^{\mathrm{K}}\)
from
\((\widehat{\mat{K}}_{l-1,c},
\widehat{\mat{V}}_{l-1,c})\)
\algref{Eq.~\eqref{eq:diag_base_k}}

\STATE Fit and quantize
\(
(\vect{a}_{l,c}^{\mathrm{K}},
 \vect{b}_{l,c}^{\mathrm{K}})
\)
for mapping
\(\mat{X}_{l,c}^{\mathrm{K}}\)
to
\(\mat{K}_{l,c}\), and compute
\(\mat{R}_{l,c}^{\mathrm{K}}\)
\algref{
Eqs.~\eqref{eq:diag_ls_objective}--%
\eqref{eq:diag_residual}
}

\STATE Encode
\(\mat{R}_{l,c}^{\mathrm{K}}\)
as
\(\bar{\mat{R}}_{l,c}^{\mathrm{K}}\),
and reconstruct
\(\widehat{\mat{K}}_{l,c}\)
\algref{
Eqs.~\eqref{eq:diag_residual_code}--%
\eqref{eq:diag_reconstruction}
}

\STATE \textnormal{\# Value}

\STATE Generate
\(\mat{X}_{l,c}^{\mathrm{V}}\)
from
\(\widehat{\mat{K}}_{l,c}\),
\(\widehat{\mat{K}}_{l-1,c}\), and
\(\widehat{\mat{V}}_{l-1,c}\)
\algref{Eq.~\eqref{eq:diag_base_v}}

\STATE Fit and quantize
\(
(\vect{a}_{l,c}^{\mathrm{V}},
 \vect{b}_{l,c}^{\mathrm{V}})
\)
for mapping
\(\mat{X}_{l,c}^{\mathrm{V}}\)
to
\(\mat{V}_{l,c}\), and compute
\(\mat{R}_{l,c}^{\mathrm{V}}\)
\algref{
Eqs.~\eqref{eq:diag_ls_objective}--%
\eqref{eq:diag_residual}
}

\STATE Encode
\(\mat{R}_{l,c}^{\mathrm{V}}\)
as
\(\bar{\mat{R}}_{l,c}^{\mathrm{V}}\),
and reconstruct
\(\widehat{\mat{V}}_{l,c}\)
\algref{
Eqs.~\eqref{eq:diag_residual_code}--%
\eqref{eq:diag_reconstruction}
}

\STATE \textnormal{return}
\(
\{
(\bar{\vect{a}}_{l,c}^{\chi},
 \bar{\vect{b}}_{l,c}^{\chi},
 \bar{\mat{R}}_{l,c}^{\chi})
\}_{\chi\in\{\mathrm{K},\mathrm{V}\}},
\,
(\widehat{\mat{K}}_{l,c},
 \widehat{\mat{V}}_{l,c})
\)

\end{algorithmic}
\end{algorithm}

\begin{algorithm}[tb]
\caption{\method DecodeChunk}
\label{alg:prismcache_decode_chunk_main}

\textnormal{Input}:
\(
\{
(\bar{\vect{a}}_{l,c}^{\chi},
 \bar{\vect{b}}_{l,c}^{\chi},
 \bar{\mat{R}}_{l,c}^{\chi})
\}_{\chi\in\{\mathrm{K},\mathrm{V}\}};
\,
(\widehat{\mat{K}}_{l-1,c},
 \widehat{\mat{V}}_{l-1,c});
\,
l>0
\)

\textnormal{Output}:
\(
(\widehat{\mat{K}}_{l,c},
 \widehat{\mat{V}}_{l,c})
\)

\begin{algorithmic}[1]

\STATE \textnormal{\# Key}

\STATE Generate
\(\mat{X}_{l,c}^{\mathrm{K}}\)
from
\((\widehat{\mat{K}}_{l-1,c},
\widehat{\mat{V}}_{l-1,c})\)
\algref{Eq.~\eqref{eq:diag_base_k}}

\STATE Decode
\(
(\bar{\vect{a}}_{l,c}^{\mathrm{K}},
 \bar{\vect{b}}_{l,c}^{\mathrm{K}})
\)
and compute
\(\widetilde{\mat{Y}}_{l,c}^{\mathrm{K}}\)
\algref{
Eqs.~\eqref{eq:diag_quant_scale}--%
\eqref{eq:diag_effective_transform}
}

\STATE Reconstruct
\(
\widehat{\mat{K}}_{l,c}
\gets
\widetilde{\mat{Y}}_{l,c}^{\mathrm{K}}
+
\mathrm{D}_{\mathrm{res}}
(\bar{\mat{R}}_{l,c}^{\mathrm{K}})
\)
\algref{Eq.~\eqref{eq:diag_reconstruction}}

\STATE \textnormal{\# Value}

\STATE Generate
\(\mat{X}_{l,c}^{\mathrm{V}}\)
from
\(\widehat{\mat{K}}_{l,c}\),
\(\widehat{\mat{K}}_{l-1,c}\), and
\(\widehat{\mat{V}}_{l-1,c}\)
\algref{Eq.~\eqref{eq:diag_base_v}}

\STATE Decode
\(
(\bar{\vect{a}}_{l,c}^{\mathrm{V}},
 \bar{\vect{b}}_{l,c}^{\mathrm{V}})
\)
and compute
\(\widetilde{\mat{Y}}_{l,c}^{\mathrm{V}}\)
\algref{
Eqs.~\eqref{eq:diag_quant_scale}--%
\eqref{eq:diag_effective_transform}
}

\STATE Reconstruct
\(
\widehat{\mat{V}}_{l,c}
\gets
\widetilde{\mat{Y}}_{l,c}^{\mathrm{V}}
+
\mathrm{D}_{\mathrm{res}}
(\bar{\mat{R}}_{l,c}^{\mathrm{V}})
\)
\algref{Eq.~\eqref{eq:diag_reconstruction}}

\STATE \textnormal{return}
\(
(\widehat{\mat{K}}_{l,c},
 \widehat{\mat{V}}_{l,c})
\)

\end{algorithmic}
\end{algorithm}

\subsection{Preliminary Experiments}
\label{app:preliminary_experiments}

\paragraph{Experimental setup.}
The preliminary experiments in Figures~\ref{fig:wbt_layerwise_evr},
\ref{fig:ccm_design}, and~\ref{fig:side_information} use Llama-3.1-8B.
We collect reference Key and Value states by recording the outputs of
the Key and Value projections during a forward pass without KV cache
compression. The diagnostic scripts sample contiguous sequences from
the WikiText-2 training split and use the same weight-derived
predictors as WBT. The scripts default to eight sequences of 1024
tokens, BF16 model inference, and a correction chunk
size of 64. Prediction errors and affine fitting are computed in
FP32. Unless otherwise indicated, the correction-structure and
side-information experiments use full-precision KV states as
predictor inputs, to isolate the effect of the correction from
recursive reconstruction errors.

\paragraph{Layer-wise predictive capability of WBT.}
For Figure~\ref{fig:wbt_layerwise_evr}, let \(\mat{Y}\) be the reference
Key or Value states of a layer for one sequence and \(\mat{X}\) be
the corresponding prediction. The explained variance ratio (EVR) is
computed as
\begin{equation}
\mathrm{EVR}
=1-\frac{\|\mat{Y}-\mat{X}\|_F^2}
{\|\mat{Y}-\ones\bar{\vect{y}}^\top\|_F^2+\epsilon},
\end{equation}
where \(\bar{\vect{y}}\) contains the channel-wise means of
\(\mat{Y}\) over tokens and \(\epsilon=10^{-12}\).
For the Oracle setting, WBT uses full-precision KV states of the
previous layer and, for Value prediction, the full-precision Key
states of the current layer.
For the Reconstructed setting, WBT uses recursively reconstructed
states. Key states are reconstructed before Value prediction,
using chunk-wise diagonal affine correction and 2-bit HIGGS residual
quantization (\(d=2,n=16\), group size 1024).
The EVR of WBT itself is measured before applying the correction;
the DiagAffine variants additionally evaluate the corrected
prediction before residual quantization. The affine parameters used
in this diagnostic are fitted without side-information quantization.
For each layer, we report the median EVR across sequences.
Negative values are clipped only for visualization.

\paragraph{Correction structure.}
Figure~\ref{fig:ccm_design}(a) evaluates head-local affine
corrections with \(k\) source channels per target channel.
Sparse corrections use \(k\in\{1,2,4,8\}\) source channels,
selected by greedy forward selection based on the current fitting
residual, followed by joint ridge-regularized fitting of their
coefficients. The dense correction uses all channels within the
same KV head, with a ridge-regularized fit.
The scales and bias are rounded to FP16 before evaluating the
corrected prediction. The script samples target channels evenly
within each head and supports strided sampling of layers and chunks.
We evenly sample four target channels per head, with a layer
stride of two and a chunk stride of four.
The ridge coefficient is set to \(10^{-6}\).

Let \(E_0\) be the sum of squared WBT prediction errors over the
evaluated targets and \(E_k\) the corresponding error after
correction. The fraction of WBT prediction error removed is
\begin{equation}
\rho_k=1-\frac{E_k}{E_0}.
\end{equation}
The side-information cost per target channel per chunk is
\begin{equation}
S_k=16(k+1)+k\lceil\log_2 d_h\rceil
\end{equation}
for sparse corrections, where \(d_h\) is the head dimension.
The first term counts the \(k\) scales and one bias; the second
counts source-channel indices. For the dense correction,
\(S_{d_h}=16(d_h+1)\) because the source indices are implicit.
Correction efficiency is \(\rho_k/S_k\).

Figure~\ref{fig:ccm_design}(b) compares two single-source
corrections: the target channel itself and the per-chunk oracle
source. For the oracle, all source channels within the same head
are evaluated and the one with the lowest squared prediction error
after FP16 parameter rounding is selected.
The same two affine scalars are fitted for each target channel
in both cases, but the target-channel correction requires no
source-channel index. Error reduction is computed from the
aggregated squared errors, as above.

Figure~\ref{fig:ccm_design}(c) compares WBT without correction,
bias-only correction, scale-only correction, and DiagAffine.
The bias-only variant fixes the scale to one, and the scale-only
variant fixes the bias to zero. Each variant is fitted independently
within each chunk using FP32 parameters without side-information
quantization. The fraction of WBT prediction error removed is
computed for each chunk and averaged over the evaluated chunks,
separately for Key and Value.

\paragraph{Side-information precision and storage allocation.}
Figure~\ref{fig:side_information}(a) varies the precision of the
DiagAffine scale and bias among INT2, INT3, INT4, INT8, and FP16.
For integer precisions, each vector is quantized independently
using group-wise asymmetric min--max quantization, with
\(G_{\mathrm{side}}=64\) and 16-bit scale and minimum metadata.
The FP16 reference directly rounds both affine vectors to FP16.
Let \(E_0\) denote the aggregated squared WBT prediction error,
\(E_q\) the error after correction with precision \(q\), and
\(E_{\mathrm{FP16}}\) the error after the FP16 correction.
The retained correction improvement is
\begin{equation}
\frac{E_0-E_q}{E_0-E_{\mathrm{FP16}}}.
\end{equation}
The storage rate includes both the quantized affine parameters
and their metadata, following Eq.~\eqref{eq:diag_side_overhead_single}.

Figure~\ref{fig:side_information}(b) compares residual quantization
with and without DiagAffine, using the same WBT predictions in
both cases. The Quantizer only curve quantizes the WBT prediction
residual \(\mat{Y}-\mat{X}\), whereas DiagAffine+Quantizer quantizes
the residual after applying the decoded INT4 diagonal affine
correction. In both cases, reconstructed states are obtained
by adding the decoded residual to the corresponding prediction.
HIGGS operating points are obtained by varying the grid
configuration. The diagnostic script supports
\((d,n)\in\{(4,4),(4,8),(4,16),(4,32),(4,64),(2,16)\}\)
with a group size of 1024.

For each configuration, the relative reconstruction MSE is
the ratio of the summed squared reconstruction error to the
summed squared reference KV states, aggregated separately for
Key and Value. The total stored rate is computed as
\begin{equation}
\frac{B_{\mathrm{res}}+B_{\mathrm{side}}}{N_{\mathrm{KV}}},
\end{equation}
where \(B_{\mathrm{res}}\) counts HIGGS code indices at their
encoded bitwidth and residual scale metadata, \(B_{\mathrm{side}}\)
counts the affine parameters and their metadata when present,
and \(N_{\mathrm{KV}}\) is the number of evaluated KV elements.
WBT parameters and previous-layer KV states are shared by both
variants and are excluded from both rates. The figure plots the
measured rate--distortion operating points; thus the comparison
isolates the allocation of compressed-stream bits between the
correction and residual rather than measuring total inference
memory.

\section{Additional Experimental Details}
\label{app:experiment_details}

\subsection{Experimental Setup Details}

\paragraph{Residual compression backends.}
We instantiate \method with HIGGS~\cite{malinovskii2025higgs},
TurboQuant$_{\mathrm{mse}}$, or
TurboQuant$_{\mathrm{prod}}$~\cite{zandieh2026turboquant}
as the residual compression backend.

For HIGGS, residuals are quantized independently for each token with a
group size of \(1024\).
The grid configurations
\((d,n)=(2,16)\), \((4,64)\), and \((4,16)\)
correspond to nominal precisions of approximately
2, 1.5, and 1 bit per element, respectively.

For TurboQuant$_{\mathrm{mse}}$,
we use the 2-bit and 1-bit MSE reconstruction quantizer with a group size of
\(32\).
For TurboQuant$_{\mathrm{prod}}$,
we use the 2-bit configuration following the original product
quantization formulation, consisting of a 1-bit MSE quantizer and a
1-bit QJL~\cite{zandieh2025qjl} residual quantizer.
The QJL projection dimension is set to the head dimension, and the
group size is set to \(32\).
Both TurboQuant variants are used as residual quantizers without
modifying WBT or CLC.

\paragraph{\method configuration.}
Unless otherwise specified,
\method uses a chunk size of \(T_c=64\),
INT4 side information,
a side-information group size of
\(G_{\mathrm{side}}=64\),
and 16-bit quantization metadata.
The first four attention-sink~\cite{xiao2024efficient} tokens and the most recent 128 tokens are
stored in full precision.
For Llama models, the layer-0 KV cache is compressed to 4 bits using the
same residual compression backend as the remaining layers.
For Qwen models, the layer-0 KV cache is retained in full precision.

\paragraph{Baseline configurations.}
For AQUA-KV~\cite{shutova2025cache},
we follow the calibration protocol specified in its original
implementation.
In particular, 256 RedPajama~\cite{weber2024redpajama} sequences, each
containing 8192 tokens, are sampled.
Among them, 224 sequences are used for predictor calibration, and the
remaining 32 sequences are used for holdout-based configuration
selection.
Unless otherwise specified,
AQUA-KV uses HIGGS with a group size of \(1024\) and the
2-bit HIGGS configuration
\((d,n)=(2,16)\)
for both calibration and system evaluation.

KIVI~\cite{liu2024kivi}
uses its standard 2-bit configuration with a group size of \(32\).

TurboQuant~\cite{zandieh2026turboquant}
is evaluated using TurboQuant$_{\mathrm{prod}}$ with a nominal precision
of 2 bits per element.
The configuration consists of a 1-bit MSE quantizer and a 1-bit QJL
residual quantizer, with a group size of \(32\) and QJL projection
dimension equal to the head dimension.
The TurboQuant baseline directly applies the quantizer to compress the
KV cache without additional predictor or correction modules.

For AsymKV~\cite{tao2025asymkv},
we use the reported 1.5-bit configuration with a group size of \(32\)
and
\((l_k,l_v)=(L,0)\),
where \(L\) denotes the number of transformer layers.

For XQuant~\cite{yang2025xquant},
we use the reported 1.38-bit configuration with a group size of \(32\),
\(
(\texttt{KQ},\texttt{VQ},\texttt{KM},\texttt{VM})
=
(L-2,2,L,L/2),
\)
and
\(
(\eta_1,\eta_2)
=
(1/6,0.045),
\), where \(L\) denotes the number of transformer layers.

\paragraph{Language-modeling evaluation.}
WikiText-2~\cite{merity2017pointer} perplexity is evaluated using the corresponding base model.
The evaluation corpus is divided into non-overlapping sequences of
8192 tokens.
The KV cache is preserved throughout each sequence and is reset between
different sequences.
The reported perplexity is computed over all evaluation tokens.

\paragraph{Long-context evaluation.}
LongBench~\cite{bai2024longbench} is evaluated using the corresponding instruction-tuned model.
We use the task-specific metric defined for each LongBench task and
report both the individual task scores and their unweighted arithmetic
mean.
The evaluated task set consists of NarrativeQA, Qasper, MultiFieldQA-en,
HotpotQA, 2WikiMultihopQA, MuSiQue, GovReport, QMSum, MultiNews, TREC,
TriviaQA, SAMSum, PassageCount, and PassageRetrieval-en.
The abbreviated table headings MFQA-en, 2WikiMQA, PsgCount, and
PsgRetr-en refer to MultiFieldQA-en, 2WikiMultihopQA, PassageCount, and
PassageRetrieval-en, respectively.

\paragraph{Hardware and software.}
WikiText-2 perplexity, calibration-distribution shift, and offline
predictor acquisition experiments are conducted on a single NVIDIA RTX
4090 GPU with 24\,GB of memory. The offline predictor acquisition
experiments use an Intel Core i9-10900X CPU and 128\,GB of host RAM.
LongBench evaluation and the online system experiments in
Figure~\ref{fig:system-evaluation} are conducted on a single NVIDIA
H20 GPU.
All experiments are implemented using PyTorch with CUDA acceleration.
For the online system evaluation, all compared methods use the same
model weights, attention kernels, cache layouts, and decoding pipeline.
Inference uses BF16, PyTorch SDPA, PyTorch 2.6.0, CUDA 12.4, and
Transformers 4.46.1, with one request and no concurrency.

\paragraph{System evaluation details.}
System experiments use Llama-3.1-8B~\cite{grattafiori2024llama} with a batch size of one.
Prompt prefilling is performed in fixed chunks of 4096 tokens.
The persistent cache-related memory in
Figure~\ref{fig:system-evaluation}(a) is measured after prompt
prefilling. It accounts for quantized KV payloads, retained
full-precision tokens, layer-0 KV states, predictor parameters,
side information, and other persistent metadata, excluding model
parameters. The reported memory excludes additional reconstruction tensors
retained by the implementation.

Decode throughput is measured over 128 autoregressively generated
tokens after prompt prefilling.
CUDA synchronization is performed immediately before and after the
timed region.
Each configuration is evaluated using one warm-up run followed by five
measured runs, and the median throughput is reported.

\subsection{Additional Calibration-Distribution Shift Results}
\label{app:calibration_shift}

We use Llama-3.1-8B and separately fit AQUA-KV predictors on
RedPajama (RP)~\cite{weber2024redpajama} and
mC4-zh (ZH)~\cite{xue2021mt5}, following the original AQUA-KV
calibration protocol described above for each domain (224 calibration
sequences and 32 holdout sequences, each containing 8192 tokens).
The experiments are conducted on a single NVIDIA RTX 4090 GPU.
Each test domain contains 32 sequences of 8192 tokens.
All methods use the 2-bit HIGGS residual quantizer, and predictions
are generated from reconstructed KV states.
WBT and WBT+DiagAffine use the same settings as in the main text
without offline calibration.
WBT-only denotes WBT without the chunk-level affine correction,
whereas WBT+DiagAffine includes the decoded affine correction.
The reported metric is the relative MSE of the Key and Value
predictions before residual quantization, averaged across layers.

\begin{table}[t]
\centering
\small
\setlength{\tabcolsep}{3pt}
\begin{tabular}{@{}lcc@{}}
\toprule
Method & RP Test & ZH Test\\
\midrule
AQUA-RP & 0.0754/0.3642 & 0.0896/0.4217\\
AQUA-ZH & 0.0835/0.3995 & 0.0430/0.1739\\
WBT-only & 0.1635/0.5847 & 0.1659/0.6228\\
WBT+DiagAffine & 0.0766/0.3619 & 0.0703/0.3469\\
\bottomrule
\end{tabular}
\caption{Relative MSE ($\downarrow$) of Key/Value predictions
averaged across layers under calibration-distribution shift.
RP and ZH denote RedPajama and mC4-zh, respectively.}
\label{tab:app_calibration_shift}
\end{table}

Table~\ref{tab:app_calibration_shift} extends
Table~\ref{tab:calibration_shift} with the WBT-only results.
Matching calibration and test distributions reduces AQUA-KV
prediction errors in both domains. On ZH, matching the
calibration distribution reduces the Key/Value prediction
errors by 52.0\%/58.8\%, respectively, relative to AQUA-RP.
On ZH, WBT+DiagAffine achieves Key/Value relative MSE of
0.0703/0.3469, compared with 0.0896/0.4217 for AQUA-RP.
On RP, WBT+DiagAffine achieves 0.0766/0.3619, compared with
0.0835/0.3995 for AQUA-ZH. WBT+DiagAffine also reduces prediction
errors relative to WBT-only on both test domains.

\subsection{Additional System Evaluation Results}
\label{app:additional_system_results}

\paragraph{Offline predictor acquisition.}
Table~\ref{tab:app_predictor_acquisition} reports the complete
offline predictor acquisition results, including wall-clock time,
peak GPU and host memory usage, and predictor storage, on the
RTX 4090 system described above. The completed measurements are
averaged over three runs. Speedup is computed as the ratio of
AQUA-KV predictor fitting time to WBT acquisition time.
The official AQUA-KV implementation encounters host-memory
exhaustion on Llama-3.1-70B in this environment, whereas WBT
acquisition completes.

\begin{table*}[t]
\centering
\small
\setlength{\tabcolsep}{5pt}
\begin{tabular}{@{}lccccc@{}}
\toprule
Model & Time (s) & Peak VRAM (GiB) & Peak RAM (GiB) & Predictor size (GiB) & Speedup\\
\midrule
Llama-3.2-1B & 522.51/3.11 & 1.25/0.57 & 59.05/0.76 & 0.02/0.04 & \(168\times\)\\
Llama-3.2-3B & 1220.04/9.31 & 1.61/0.71 & 114.42/1.15 & 0.16/0.26 & \(131\times\)\\
Llama-3.1-8B & 1529/10.51 & 2.19/0.75 & 114.38/1.19 & 0.18/0.30 & \(145\times\)\\
Qwen2.5-3B & 923.53/2.82 & 1.47/0.52 & 47.78/0.74 & 0.01/0.02 & \(327\times\)\\
Qwen2.5-7B & 1053.24/4.17 & 2.32/0.60 & 87.39/0.82 & 0.04/0.07 & \(253\times\)\\
Llama-3.1-70B & --/26.54 & --/0.97 & OOM/1.72 & --/0.77 & --\\
\bottomrule
\end{tabular}
\caption{Complete offline predictor acquisition costs
(AQUA-KV/\method{}) and speedup relative to AQUA-KV.
Completed measurements are averaged over three runs.
OOM indicates host-memory exhaustion.}
\label{tab:app_predictor_acquisition}
\end{table*}

\paragraph{Prefill overhead.}
Under the same online system evaluation settings as
Figure~\ref{fig:system-evaluation}, we additionally measure
prefill throughput at context lengths of 8K--64K.
For a fixed number of prompt tokens, the relative latency increase
is computed as the ratio of AQUA-KV throughput to \method{}
throughput minus one.

\begin{table}[t]
\centering
\small
\setlength{\tabcolsep}{3pt}
\begin{tabular}{@{}lccc@{}}
\toprule
Context & AQUA-KV & \method{} & Latency increase\\
\midrule
8K  & 2863.8 & 2773.9 & 3.24\%\\
16K & 2389.8 & 2290.1 & 4.35\%\\
32K & 1825.6 & 1723.6 & 5.92\%\\
64K & 1232.4 & 1137.7 & 8.32\%\\
\bottomrule
\end{tabular}
\caption{Prefill throughput (tokens/s) and relative prefill
latency increase of \method{} compared with AQUA-KV.}
\label{tab:app_prefill}
\end{table}

\subsection{Detailed Evaluation and Ablation Results}
Tables~\ref{tab:app_llama3.2_1b},
\ref{tab:app_llama3.2_3b},
\ref{tab:app_llama3.1_8b},
\ref{tab:app_qwen2.5_3b}, and
\ref{tab:app_qwen2.5_7b}
provide the complete quality evaluation results corresponding to the
experiments reported in the main paper, including WikiText-2
perplexity, LongBench average scores, and individual LongBench task
scores for all evaluated models and compression configurations.
Tables~\ref{tab:app_llama3.2_3b_ablation_component} and
\ref{tab:app_llama3.2_3b_ablation_Tc}
provide the component-ablation and chunk-size-ablation results,
respectively.
The value in the \textbf{Bits} column denotes the nominal KV-cache
precision associated with the corresponding method configuration,
following Table~\ref{tab:main_results}. It does not include
additional storage for side information, predictor parameters,
quantization metadata, or the full-precision tokens and layer-0
handling of each method.

\begin{table*}[t]
\centering
\small
\setlength{\tabcolsep}{2pt}
\renewcommand{\arraystretch}{1.2}

\begin{tabular}{
>{\raggedright\arraybackslash}p{3.2cm}
>{\centering\arraybackslash}p{0.7cm}
>{\centering\arraybackslash}p{0.8cm}
>{\centering\arraybackslash}p{0.8cm}
*{14}{>{\centering\arraybackslash}p{0.69cm}}
}
\toprule

\multirow[c]{2}{*}[-2.2em]{\textbf{Method}}
&
\multirow[c]{2}{*}[-2.2em]{\textbf{Bits}}
&
\multirow[c]{2}{*}[-2.2em]{
  \makecell[c]{\textbf{WT-2}\\\textbf{PPL}$\downarrow$}
}
&
\multirow[c]{2}{*}[-2.2em]{
  \makecell[c]{\textbf{LB}\\\textbf{Avg.}$\uparrow$}
}
&
\multicolumn{14}{c}{\textbf{LongBench Subtasks}}
\\

\cmidrule(lr){5-18}

&
&
&
&
\rotatebox{90}{\footnotesize NarrativeQA}
&
\rotatebox{90}{\footnotesize Qasper}
&
\rotatebox{90}{\footnotesize MFQA-en}
&
\rotatebox{90}{\footnotesize HotpotQA}
&
\rotatebox{90}{\footnotesize 2WikiMQA}
&
\rotatebox{90}{\footnotesize MuSiQue}

&
\rotatebox{90}{\footnotesize GovReport}
&
\rotatebox{90}{\footnotesize QMSum}
&
\rotatebox{90}{\footnotesize MultiNews}
&
\rotatebox{90}{\footnotesize TREC}
&
\rotatebox{90}{\footnotesize TriviaQA}
&
\rotatebox{90}{\footnotesize SAMSum}
&
\rotatebox{90}{\footnotesize PsgCount}
&
\rotatebox{90}{\footnotesize PsgRetr-en}

\\

\midrule

Full Cache
&16
&8.66
&30.86
&20.56
&15.86
&43.07
&34.95
&30.89
&17.71
&29.23
&21.64
&25.85
&64.50
&80.85
&38.77
&3.64
&4.50
\\

\midrule

KIVI
&2
&9.63
&28.23
&15.63
&15.21
&40.10
&30.45
&26.69
&12.98
&28.58
&21.52
&25.00
&58.50
&75.08
&37.11
&3.57
&4.73
\\

TurboQuant
&2
&133.57
&13.30
&1.51
&11.99
&19.78
&8.03
&17.04
&3.14
&12.73
&13.96
&20.04
&33.00
&24.56
&16.77
&2.16
&1.45
\\

AQUA-KV({\scriptsize HIGGS})
&2
&10.03
&30.07
&19.72
&16.12
&41.83
&32.22
&31.73
&17.22
&27.18
&21.23
&25.55
&61.50
&79.19
&37.88
&4.64
&5.00
\\

\method{}({\scriptsize HIGGS})
&2
&9.59
&29.14
&19.04
&16.85
&39.93
&32.39
&34.15
&12.89
&26.40
&20.93
&24.46
&59.00
&79.15
&36.18
&2.89
&3.75
\\

\method{}({\scriptsize TurboQuant$_{\mathrm{prod}}$})
&2
&10.07
&29.71
&18.20
&19.13
&39.87
&32.81
&30.48
&16.23
&28.26
&21.61
&25.45
&60.00
&78.03
&38.38
&3.53
&4.00
\\

\method{}({\scriptsize TurboQuant$_{\mathrm{mse}}$})
&2
&9.41
&29.37
&19.76
&16.82
&39.81
&32.72
&31.94
&15.03
&26.22
&21.23
&24.46
&60.00
&78.25
&36.93
&3.55
&4.50
\\

\midrule

AsymKV
&1.5
&50.25
&19.62
&4.29
&13.24
&26.37
&21.62
&21.58
&8.81
&18.43
&15.15
&21.76
&47.50
&39.73
&31.42
&1.38
&3.43
\\

AQUA-KV({\scriptsize HIGGS})
&1.5
&10.20
&28.27
&17.34
&14.19
&38.72
&29.03
&27.91
&13.51
&25.12
&20.84
&24.39
&60.00
&78.45
&37.16
&4.50
&4.56
\\

\method{}({\scriptsize HIGGS})
&1.5
&10.27
&27.66
&17.69
&16.24
&36.34
&27.45
&30.82
&15.34
&23.91
&20.18
&23.64
&55.50
&77.41
&34.79
&3.69
&4.25
\\

\midrule

XQuant
&1.38
&34.14
&22.71
&14.22
&12.28
&28.46
&26.04
&24.20
&8.90
&19.13
&19.42
&17.07
&44.00
&68.87
&27.55
&3.33
&4.50
\\

AQUA-KV({\scriptsize HIGGS})
&1
&11.88
&24.05
&13.73
&13.18
&29.71
&24.89
&23.14
&10.13
&20.58
&19.35
&20.80
&48.00
&71.20
&31.20
&7.17
&3.65
\\

\method{}({\scriptsize HIGGS})
&1
&12.53
&22.10
&15.98
&13.72
&26.36
&24.74
&22.82
&9.81
&20.25
&18.53
&19.63
&31.50
&70.72
&28.93
&1.80
&4.56
\\

\method{}({\scriptsize TurboQuant$_{\mathrm{mse}}$})
&1
&12.48
&21.76
&13.27
&13.91
&26.10
&26.05
&22.11
&7.93
&20.50
&18.59
&19.72
&32.50
&67.78
&27.44
&4.50
&4.17
\\

\bottomrule

\end{tabular}
\caption{
Llama-3.2-1B~\cite{grattafiori2024llama} results on WikiText-2 and LongBench.
WT-2 PPL denotes perplexity measured using the Llama-3.2-1B base
model.
LB Avg. denotes the unweighted arithmetic mean of the 14 listed
LongBench task scores obtained using the corresponding
instruction-tuned model.
Bits denotes the nominal KV-cache precision of each configuration.
}
\label{tab:app_llama3.2_1b}
\end{table*}

\begin{table*}[t]
\centering
\small
\setlength{\tabcolsep}{2pt}
\renewcommand{\arraystretch}{1.2}

\begin{tabular}{
>{\raggedright\arraybackslash}p{3.2cm}
>{\centering\arraybackslash}p{0.7cm}
>{\centering\arraybackslash}p{0.8cm}
>{\centering\arraybackslash}p{0.8cm}
*{14}{>{\centering\arraybackslash}p{0.69cm}}
}
\toprule

\multirow[c]{2}{*}[-2.2em]{\textbf{Method}}
&
\multirow[c]{2}{*}[-2.2em]{\textbf{Bits}}
&
\multirow[c]{2}{*}[-2.2em]{
  \makecell[c]{\textbf{WT-2}\\\textbf{PPL}$\downarrow$}
}
&
\multirow[c]{2}{*}[-2.2em]{
  \makecell[c]{\textbf{LB}\\\textbf{Avg.}$\uparrow$}
}
&
\multicolumn{14}{c}{\textbf{LongBench Subtasks}}
\\

\cmidrule(lr){5-18}

&
&
&
&
\rotatebox{90}{\footnotesize NarrativeQA}
&
\rotatebox{90}{\footnotesize Qasper}
&
\rotatebox{90}{\footnotesize MFQA-en}
&
\rotatebox{90}{\footnotesize HotpotQA}
&
\rotatebox{90}{\footnotesize 2WikiMQA}
&
\rotatebox{90}{\footnotesize MuSiQue}

&
\rotatebox{90}{\footnotesize GovReport}
&
\rotatebox{90}{\footnotesize QMSum}
&
\rotatebox{90}{\footnotesize MultiNews}
&
\rotatebox{90}{\footnotesize TREC}
&
\rotatebox{90}{\footnotesize TriviaQA}
&
\rotatebox{90}{\footnotesize SAMSum}
&
\rotatebox{90}{\footnotesize PsgCount}
&
\rotatebox{90}{\footnotesize PsgRetr-en}

\\

\midrule

Full Cache
&16
&6.98
&44.57
&24.75
&40.54
&51.10
&54.06
&41.07
&25.05
&33.89
&24.03
&25.83
&71.50
&88.89
&43.24
&2.50
&97.50
\\

\midrule

KIVI
&2
&7.30
&43.01
&23.31
&37.62
&50.66
&49.48
&39.24
&23.94
&32.90
&23.76
&26.28
&71.50
&87.96
&42.38
&6.06
&87.00
\\

TurboQuant
&2
&8.58
&38.93
&20.64
&35.94
&49.51
&45.56
&37.53
&20.00
&32.28
&22.76
&25.93
&69.50
&85.40
&38.46
&1.03
&60.50
\\

AQUA-KV({\scriptsize HIGGS})
&2
&7.03
&43.37
&23.80
&39.38
&50.37
&50.74
&39.98
&25.96
&31.75
&23.79
&25.81
&71.00
&88.11
&42.51
&1.00
&93.00
\\

\method{}({\scriptsize HIGGS})
&2
&7.06
&43.52
&23.89
&38.69
&51.70
&52.06
&40.66
&25.05
&32.05
&23.95
&25.36
&70.00
&88.46
&41.82
&2.54
&93.00
\\

\method{}({\scriptsize TurboQuant$_{\mathrm{prod}}$})
&2
&7.58
&43.67
&24.54
&36.62
&50.85
&51.27
&39.82
&25.53
&33.63
&24.29
&25.81
&72.50
&88.81
&42.94
&0.72
&94.00
\\

\method{}({\scriptsize TurboQuant$_{\mathrm{mse}}$})
&2
&7.07
&43.27
&23.06
&37.31
&51.32
&51.27
&40.85
&26.46
&31.28
&23.77
&25.16
&70.50
&88.78
&41.51
&2.50
&92.00
\\

\midrule

AsymKV
&1.5
&10.90
&35.11
&17.89
&30.91
&45.23
&39.43
&34.71
&15.20
&32.38
&23.02
&26.47
&68.00
&81.24
&43.07
&0.50
&33.50
\\

AQUA-KV({\scriptsize HIGGS})
&1.5
&7.19
&41.93
&24.52
&38.93
&51.22
&50.88
&37.13
&23.81
&29.63
&23.32
&24.80
&67.00
&87.47
&41.88
&1.00
&85.50
\\

\method{}({\scriptsize HIGGS})
&1.5
&7.23
&41.58
&23.99
&34.14
&50.38
&51.63
&37.26
&24.50
&29.42
&23.16
&24.92
&65.00
&87.20
&41.13
&3.00
&86.33
\\

\midrule

XQuant
&1.38
&11.47
&38.18
&23.91
&34.09
&50.47
&53.63
&40.53
&24.61
&28.63
&22.97
&24.35
&70.00
&88.12
&42.11
&2.53
&28.50
\\

AQUA-KV({\scriptsize HIGGS})
&1
&7.71
&34.44
&22.51
&29.80
&43.54
&41.71
&33.43
&17.04
&24.15
&21.20
&22.11
&54.00
&85.70
&39.01
&1.50
&46.50
\\

\method{}({\scriptsize HIGGS})
&1
&7.86
&34.10
&18.38
&26.33
&44.47
&40.87
&32.48
&17.28
&24.37
&21.06
&21.74
&50.50
&80.86
&38.07
&2.50
&58.50
\\

\method{}({\scriptsize TurboQuant$_{\mathrm{mse}}$})
&1
&7.84
&33.65
&19.42
&26.97
&41.80
&40.78
&31.45
&15.83
&24.26
&21.22
&21.53
&48.00
&82.35
&37.50
&4.00
&56.00
\\

\bottomrule

\end{tabular}
\caption{
Llama-3.2-3B~\cite{grattafiori2024llama} results on WikiText-2 and LongBench.
WT-2 PPL denotes perplexity measured using the Llama-3.2-3B base
model.
LB Avg. denotes the unweighted arithmetic mean of the 14 listed
LongBench task scores obtained using the corresponding
instruction-tuned model.
Bits denotes the nominal KV-cache precision of each configuration.
}
\label{tab:app_llama3.2_3b}
\end{table*}

\begin{table*}[t]
\centering
\small
\setlength{\tabcolsep}{2pt}
\renewcommand{\arraystretch}{1.2}

\begin{tabular}{
>{\raggedright\arraybackslash}p{3.2cm}
>{\centering\arraybackslash}p{0.7cm}
>{\centering\arraybackslash}p{0.8cm}
>{\centering\arraybackslash}p{0.8cm}
*{14}{>{\centering\arraybackslash}p{0.69cm}}
}
\toprule

\multirow[c]{2}{*}[-2.2em]{\textbf{Method}}
&
\multirow[c]{2}{*}[-2.2em]{\textbf{Bits}}
&
\multirow[c]{2}{*}[-2.2em]{
  \makecell[c]{\textbf{WT-2}\\\textbf{PPL}$\downarrow$}
}
&
\multirow[c]{2}{*}[-2.2em]{
  \makecell[c]{\textbf{LB}\\\textbf{Avg.}$\uparrow$}
}
&
\multicolumn{14}{c}{\textbf{LongBench Subtasks}}
\\

\cmidrule(lr){5-18}

&
&
&
&
\rotatebox{90}{\footnotesize NarrativeQA}
&
\rotatebox{90}{\footnotesize Qasper}
&
\rotatebox{90}{\footnotesize MFQA-en}
&
\rotatebox{90}{\footnotesize HotpotQA}
&
\rotatebox{90}{\footnotesize 2WikiMQA}
&
\rotatebox{90}{\footnotesize MuSiQue}

&
\rotatebox{90}{\footnotesize GovReport}
&
\rotatebox{90}{\footnotesize QMSum}
&
\rotatebox{90}{\footnotesize MultiNews}
&
\rotatebox{90}{\footnotesize TREC}
&
\rotatebox{90}{\footnotesize TriviaQA}
&
\rotatebox{90}{\footnotesize SAMSum}
&
\rotatebox{90}{\footnotesize PsgCount}
&
\rotatebox{90}{\footnotesize PsgRetr-en}

\\

\midrule

Full Cache
&16
&5.61
&48.12
&29.37
&44.76
&55.62
&57.61
&48.85
&32.72
&34.65
&25.39
&26.74
&73.00
&91.65
&43.77
&10.08
&99.50
\\

\midrule

KIVI
&2
&5.77
&47.35
&31.15
&44.05
&56.41
&54.58
&46.45
&29.07
&35.07
&25.33
&26.52
&72.50
&90.43
&43.75
&8.53
&99.00
\\

TurboQuant
&2
&6.86
&44.67
&27.63
&40.63
&51.11
&52.56
&46.13
&28.60
&32.91
&24.63
&26.15
&71.00
&91.83
&42.65
&5.74
&83.83
\\

AQUA-KV({\scriptsize HIGGS})
&2
&5.73
&47.86
&30.48
&44.39
&55.81
&56.89
&49.25
&33.80
&32.80
&25.45
&26.26
&71.50
&91.99
&42.66
&9.25
&99.50
\\

\method{}({\scriptsize HIGGS})
&2
&5.73
&47.50
&30.26
&44.30
&56.08
&57.22
&48.05
&33.03
&33.28
&25.02
&26.60
&71.00
&91.65
&43.46
&5.58
&99.50
\\

\method{}({\scriptsize TurboQuant$_{\mathrm{prod}}$})
&2
&5.88
&48.01
&29.73
&43.23
&54.80
&56.04
&51.79
&35.26
&34.51
&25.25
&26.88
&73.00
&90.85
&44.10
&7.23
&99.50
\\

\method{}({\scriptsize TurboQuant$_{\mathrm{mse}}$})
&2
&5.73
&47.43
&30.46
&44.37
&54.73
&56.75
&47.65
&30.27
&33.27
&25.41
&26.57
&71.00
&91.12
&42.79
&10.17
&99.50
\\

\midrule

AsymKV
&1.5
&6.98
&42.51
&25.27
&36.08
&48.92
&50.04
&37.34
&26.23
&35.68
&25.32
&27.87
&68.54
&85.86
&43.21
&5.57
&79.23
\\

AQUA-KV({\scriptsize HIGGS})
&1.5
&5.86
&46.76
&28.86
&45.32
&55.98
&56.75
&46.11
&29.56
&31.17
&24.99
&25.62
&69.00
&91.40
&43.36
&6.50
&100.00
\\

\method{}({\scriptsize HIGGS})
&1.5
&5.85
&46.45
&29.97
&41.93
&55.73
&56.54
&46.31
&30.21
&31.35
&25.00
&25.61
&67.50
&91.07
&42.57
&6.50
&100.00
\\

\midrule

XQuant
&1.38
&9.74
&43.74
&27.99
&39.65
&54.15
&55.51
&45.23
&31.55
&29.69
&23.72
&24.23
&68.00
&87.86
&41.12
&10.18
&73.50
\\

AQUA-KV({\scriptsize HIGGS})
&1
&6.25
&43.17
&29.19
&39.05
&49.45
&52.17
&44.53
&27.45
&25.67
&23.95
&23.74
&55.00
&89.85
&41.38
&6.42
&96.50
\\

\method{}({\scriptsize HIGGS})
&1
&6.28
&40.37
&28.98
&35.09
&45.10
&48.09
&37.22
&25.93
&25.56
&22.97
&22.82
&45.50
&88.43
&39.52
&3.75
&96.25
\\

\method{}({\scriptsize TurboQuant$_{\mathrm{mse}}$})
&1
&6.30
&40.00
&26.86
&36.32
&44.96
&46.65
&41.42
&25.02
&25.53
&22.98
&22.65
&42.00
&88.35
&39.27
&4.17
&93.88
\\

\bottomrule
\end{tabular}
\caption{
Llama-3.1-8B~\cite{grattafiori2024llama} results on WikiText-2 and LongBench.
WT-2 PPL denotes perplexity measured using the Llama-3.1-8B base
model.
LB Avg. denotes the unweighted arithmetic mean of the 14 listed
LongBench task scores obtained using the corresponding
instruction-tuned model.
Bits denotes the nominal KV-cache precision of each configuration.
}
\label{tab:app_llama3.1_8b}
\end{table*}

\begin{table*}[t]
\centering
\small
\setlength{\tabcolsep}{2pt}
\renewcommand{\arraystretch}{1.2}

\begin{tabular}{
>{\raggedright\arraybackslash}p{3.2cm}
>{\centering\arraybackslash}p{0.7cm}
>{\centering\arraybackslash}p{0.8cm}
>{\centering\arraybackslash}p{0.8cm}
*{14}{>{\centering\arraybackslash}p{0.69cm}}
}
\toprule

\multirow[c]{2}{*}[-2.2em]{\textbf{Method}}
&
\multirow[c]{2}{*}[-2.2em]{\textbf{Bits}}
&
\multirow[c]{2}{*}[-2.2em]{
  \makecell[c]{\textbf{WT-2}\\\textbf{PPL}$\downarrow$}
}
&
\multirow[c]{2}{*}[-2.2em]{
  \makecell[c]{\textbf{LB}\\\textbf{Avg.}$\uparrow$}
}
&
\multicolumn{14}{c}{\textbf{LongBench Subtasks}}
\\

\cmidrule(lr){5-18}

&
&
&
&
\rotatebox{90}{\footnotesize NarrativeQA}
&
\rotatebox{90}{\footnotesize Qasper}
&
\rotatebox{90}{\footnotesize MFQA-en}
&
\rotatebox{90}{\footnotesize HotpotQA}
&
\rotatebox{90}{\footnotesize 2WikiMQA}
&
\rotatebox{90}{\footnotesize MuSiQue}

&
\rotatebox{90}{\footnotesize GovReport}
&
\rotatebox{90}{\footnotesize QMSum}
&
\rotatebox{90}{\footnotesize MultiNews}
&
\rotatebox{90}{\footnotesize TREC}
&
\rotatebox{90}{\footnotesize TriviaQA}
&
\rotatebox{90}{\footnotesize SAMSum}
&
\rotatebox{90}{\footnotesize PsgCount}
&
\rotatebox{90}{\footnotesize PsgRetr-en}

\\

\midrule

Full Cache
&16
&7.14
&38.87
&22.27
&37.34
&49.22
&46.68
&35.99
&20.81
&31.79
&23.22
&22.87
&69.00
&87.61
&44.87
&2.50
&50.00
\\

\midrule

KIVI
&2
&7.45
&36.78
&22.49
&34.74
&45.98
&47.03
&33.94
&19.21
&30.31
&22.41
&22.51
&68.50
&87.60
&42.21
&5.00
&33.00
\\

TurboQuant
&2
&9.81
&32.73
&18.28
&29.56
&40.32
&43.43
&30.02
&13.58
&28.15
&21.44
&22.63
&69.00
&84.11
&38.62
&2.55
&16.50
\\

AQUA-KV({\scriptsize HIGGS})
&2
&7.20
&38.41
&20.40
&37.31
&48.22
&47.41
&36.46
&20.41
&30.29
&23.02
&22.79
&69.50
&86.43
&44.01
&3.50
&48.00
\\

\method{}({\scriptsize HIGGS})
&2
&7.21
&37.94
&20.75
&35.99
&47.90
&46.87
&34.52
&21.47
&30.47
&22.84
&22.28
&68.25
&86.51
&43.30
&3.50
&46.50
\\

\method{}({\scriptsize TurboQuant$_{\mathrm{prod}}$})
&2
&7.22
&37.31
&22.05
&36.37
&46.46
&45.85
&35.47
&21.41
&31.45
&22.42
&22.69
&69.00
&86.45
&43.70
&3.00
&36.00
\\

\method{}({\scriptsize TurboQuant$_{\mathrm{mse}}$})
&2
&7.23
&37.87
&21.53
&35.57
&47.69
&46.69
&35.17
&20.01
&30.11
&22.47
&22.08
&68.50
&87.21
&43.20
&3.00
&47.00
\\

\midrule

AsymKV
&1.5
&10.25
&29.57
&16.89
&24.19
&30.78
&32.08
&23.20
&15.28
&26.75
&21.23
&22.42
&59.00
&78.82
&39.87
&2.76
&20.75
\\

AQUA-KV({\scriptsize HIGGS})
&1.5
&7.33
&37.61
&21.01
&36.99
&47.09
&47.57
&36.85
&19.47
&29.58
&22.75
&22.16
&69.00
&85.98
&42.57
&3.50
&42.00
\\

\method{}({\scriptsize HIGGS})
&1.5
&7.34
&37.25
&22.14
&34.89
&45.66
&45.22
&34.61
&19.85
&29.02
&22.53
&21.68
&65.50
&86.20
&42.16
&4.00
&48.00
\\

\midrule

XQuant
&1.38
&14.18
&21.83
&9.21
&17.09
&21.55
&29.76
&24.70
&8.28
&16.02
&15.98
&11.99
&43.00
&64.54
&35.01
&4.50
&4.00
\\

AQUA-KV({\scriptsize HIGGS})
&1
&7.98
&33.36
&20.11
&32.02
&40.75
&43.43
&32.24
&14.65
&23.66
&21.56
&20.04
&53.50
&82.08
&40.97
&3.00
&39.00
\\

\method{}({\scriptsize HIGGS})
&1
&7.99
&32.24
&20.06
&30.58
&40.02
&43.49
&31.13
&16.53
&24.59
&20.93
&20.11
&39.50
&82.26
&39.23
&3.50
&39.50
\\

\method{}({\scriptsize TurboQuant$_{\mathrm{mse}}$})
&1
&8.12
&31.00
&19.66
&29.23
&38.90
&41.89
&28.03
&15.30
&24.06
&20.69
&20.14
&38.00
&80.36
&40.27
&2.00
&35.50
\\

\bottomrule

\end{tabular}
\caption{
Qwen2.5-3B~\cite{qwen2025qwen25technicalreport} results on WikiText-2 and LongBench.
WT-2 PPL denotes perplexity measured using the Qwen2.5-3B base model.
LB Avg. denotes the unweighted arithmetic mean of the 14 listed
LongBench task scores obtained using the corresponding
instruction-tuned model.
Bits denotes the nominal KV-cache precision of each configuration.
}
\label{tab:app_qwen2.5_3b}
\end{table*}

\begin{table*}[t]
\centering
\small
\setlength{\tabcolsep}{2pt}
\renewcommand{\arraystretch}{1.2}

\begin{tabular}{
>{\raggedright\arraybackslash}p{3.2cm}
>{\centering\arraybackslash}p{0.7cm}
>{\centering\arraybackslash}p{0.8cm}
>{\centering\arraybackslash}p{0.8cm}
*{14}{>{\centering\arraybackslash}p{0.69cm}}
}
\toprule

\multirow[c]{2}{*}[-2.2em]{\textbf{Method}}
&
\multirow[c]{2}{*}[-2.2em]{\textbf{Bits}}
&
\multirow[c]{2}{*}[-2.2em]{
  \makecell[c]{\textbf{WT-2}\\\textbf{PPL}$\downarrow$}
}
&
\multirow[c]{2}{*}[-2.2em]{
  \makecell[c]{\textbf{LB}\\\textbf{Avg.}$\uparrow$}
}
&
\multicolumn{14}{c}{\textbf{LongBench Subtasks}}
\\

\cmidrule(lr){5-18}

&
&
&
&
\rotatebox{90}{\footnotesize NarrativeQA}
&
\rotatebox{90}{\footnotesize Qasper}
&
\rotatebox{90}{\footnotesize MFQA-en}
&
\rotatebox{90}{\footnotesize HotpotQA}
&
\rotatebox{90}{\footnotesize 2WikiMQA}
&
\rotatebox{90}{\footnotesize MuSiQue}

&
\rotatebox{90}{\footnotesize GovReport}
&
\rotatebox{90}{\footnotesize QMSum}
&
\rotatebox{90}{\footnotesize MultiNews}
&
\rotatebox{90}{\footnotesize TREC}
&
\rotatebox{90}{\footnotesize TriviaQA}
&
\rotatebox{90}{\footnotesize SAMSum}
&
\rotatebox{90}{\footnotesize PsgCount}
&
\rotatebox{90}{\footnotesize PsgRetr-en}

\\

\midrule

Full Cache
&16
&6.13
&46.74
&28.34
&43.36
&52.59
&57.70
&47.19
&29.67
&31.96
&23.64
&23.94
&71.50
&89.97
&46.05
&8.50
&100.00
\\

\midrule

KIVI
&2
&6.28
&45.52
&28.02
&42.49
&51.43
&54.83
&45.63
&30.01
&30.92
&23.22
&23.23
&71.50
&88.76
&45.22
&8.00
&94.00
\\

TurboQuant
&2
&9.02
&40.72
&25.31
&38.14
&45.19
&48.96
&35.69
&25.03
&28.16
&23.03
&22.63
&69.50
&81.52
&39.46
&10.08
&77.33
\\

AQUA-KV({\scriptsize HIGGS})
&2
&6.17
&46.67
&28.72
&42.43
&51.96
&57.61
&47.09
&31.31
&31.19
&23.89
&23.38
&71.50
&89.91
&46.38
&8.00
&100.00
\\

\method{}({\scriptsize HIGGS})
&2
&6.48
&46.39
&28.34
&44.18
&52.92
&57.41
&46.86
&29.35
&30.60
&23.13
&23.15
&71.00
&89.47
&46.11
&8.50
&98.50
\\

\method{}({\scriptsize TurboQuant$_{\mathrm{prod}}$})
&2
&6.61
&45.79
&27.00
&42.62
&52.73
&56.94
&45.75
&29.06
&31.11
&23.40
&22.79
&70.00
&87.48
&45.18
&8.00
&99.00
\\

\method{}({\scriptsize TurboQuant$_{\mathrm{mse}}$})
&2
&6.44
&45.93
&28.98
&42.10
&51.78
&55.72
&46.99
&29.00
&30.40
&23.34
&23.17
&71.50
&87.73
&44.34
&8.50
&99.50
\\

\midrule

AsymKV
&1.5
&7.43
&41.92
&24.62
&39.32
&49.42
&50.95
&42.14
&23.30
&28.89
&22.88
&23.55
&64.96
&84.74
&44.68
&8.46
&78.96
\\

AQUA-KV({\scriptsize HIGGS})
&1.5
&6.81
&45.47
&27.15
&41.72
&52.54
&55.99
&46.88
&30.67
&29.32
&23.20
&20.97
&71.00
&88.87
&42.74
&8.00
&97.50
\\

\method{}({\scriptsize HIGGS})
&1.5
&6.60
&45.32
&27.27
&42.44
&51.82
&54.69
&44.93
&29.66
&29.70
&23.27
&22.82
&70.50
&88.19
&43.71
&8.00
&97.50
\\

\midrule

XQuant
&1.38
&13.38
&35.10
&23.39
&28.64
&33.77
&47.19
&37.39
&21.65
&20.16
&19.57
&17.07
&51.50
&80.37
&41.22
&8.50
&61.00
\\

AQUA-KV({\scriptsize HIGGS})
&1
&7.27
&42.43
&26.49
&38.05
&46.64
&53.33
&43.64
&25.47
&23.47
&21.90
&16.73
&63.00
&88.60
&41.16
&8.00
&97.50
\\

\method{}({\scriptsize HIGGS})
&1
&7.13
&39.87
&26.18
&37.51
&43.60
&44.27
&36.00
&22.16
&26.99
&21.96
&21.47
&46.50
&85.96
&41.27
&9.00
&95.25
\\

\method{}({\scriptsize TurboQuant$_{\mathrm{mse}}$})
&1
&7.14
&40.29
&25.99
&37.12
&42.62
&48.29
&35.66
&20.84
&26.59
&22.13
&21.45
&49.00
&86.68
&42.14
&8.50
&97.00
\\

\bottomrule

\end{tabular}
\caption{
Qwen2.5-7B~\cite{qwen2025qwen25technicalreport} results on WikiText-2 and LongBench.
WT-2 PPL denotes perplexity measured using the Qwen2.5-7B base model.
LB Avg. denotes the unweighted arithmetic mean of the 14 listed
LongBench task scores obtained using the corresponding
instruction-tuned model.
Bits denotes the nominal KV-cache precision of each configuration.
}
\label{tab:app_qwen2.5_7b}
\end{table*}

\begin{table*}[t]
\centering
\footnotesize
\setlength{\tabcolsep}{2pt}
\renewcommand{\arraystretch}{1.2}

\begin{tabular}{
>{\raggedright\arraybackslash}p{1.85cm}
>{\centering\arraybackslash}p{3.01cm}
>{\centering\arraybackslash}p{0.65cm}
>{\centering\arraybackslash}p{0.65cm}
*{14}{>{\centering\arraybackslash}p{0.65cm}}
}
\toprule

\multirow[c]{2}{*}[-2.2em]{\textbf{Backend}}
&
\multirow[c]{2}{*}[-2.2em]{\textbf{Variant}}
&
\multirow[c]{2}{*}[-2.2em]{
  \makecell[c]{\textbf{WT-2}\\\textbf{PPL}$\downarrow$}
}
&
\multirow[c]{2}{*}[-2.2em]{
  \makecell[c]{\textbf{LB}\\\textbf{Avg.}$\uparrow$}
}
&
\multicolumn{14}{c}{\textbf{LongBench Subtasks}}
\\

\cmidrule(lr){5-18}

&
&
&
&
\rotatebox{90}{\footnotesize NarrativeQA}
&
\rotatebox{90}{\footnotesize Qasper}
&
\rotatebox{90}{\footnotesize MFQA-en}
&
\rotatebox{90}{\footnotesize HotpotQA}
&
\rotatebox{90}{\footnotesize 2WikiMQA}
&
\rotatebox{90}{\footnotesize MuSiQue}

&
\rotatebox{90}{\footnotesize GovReport}
&
\rotatebox{90}{\footnotesize QMSum}
&
\rotatebox{90}{\footnotesize MultiNews}
&
\rotatebox{90}{\footnotesize TREC}
&
\rotatebox{90}{\footnotesize TriviaQA}
&
\rotatebox{90}{\footnotesize SAMSum}
&
\rotatebox{90}{\footnotesize PsgCount}
&
\rotatebox{90}{\footnotesize PsgRetr-en}

\\

\midrule

Full Cache
&-
&6.98
&44.57
&24.75
&40.54
&51.10
&54.06
&41.07
&25.05
&33.89
&24.03
&25.83
&71.50
&88.89
&43.24
&2.50
&97.50
\\

\midrule

HIGGS
&Quantizer-only
&17.60
&12.36
&3.13
&16.49
&15.82
&10.42
&15.37
&1.34
&8.51
&7.64
&12.87
&37.00
&32.31
&6.53
&0.95
&4.67
\\

HIGGS
&WBT+Quantizer
&9.73
&27.83
&12.34
&25.63
&40.90
&35.24
&33.60
&12.79
&21.11
&20.60
&21.74
&49.00
&75.58
&31.56
&3.50
&6.00
\\

HIGGS
&Identity Predictor+CLC
&9.58
&22.99
&14.90
&19.76
&26.72
&34.36
&25.21
&9.57
&19.41
&16.40
&17.29
&32.00
&74.49
&25.78
&1.00
&5.00
\\

HIGGS
&\method
&7.86
&34.10
&18.38
&26.33
&44.47
&40.87
&32.48
&17.28
&24.37
&21.06
&21.74
&50.50
&80.86
&38.07
&2.50
&58.50
\\
\midrule

TurboQuant$_{\mathrm{mse}}$
&Quantizer-only
&22.34
&9.10
&1.56
&16.79
&15.66
&7.75
&10.99
&0.49
&4.99
&5.17
&10.11
&24.5
&21.74
&5.31
&0.06
&2.31
\\

TurboQuant$_{\mathrm{mse}}$
&WBT+Quantizer
&9.87
&27.98
&12.48
&26.92
&38.79
&35.46
&32.85
&13.28
&20.01
&20.69
&21.80
&42.00
&78.83
&33.06
&6.50
&9.00
\\

TurboQuant$_{\mathrm{mse}}$
&Identity Predictor+CLC
&9.76
&22.36
&12.48
&17.84
&26.08
&33.37
&21.65
&9.28
&18.75
&16.22
&16.71
&32.50
&76.87
&23.72
&2.00
&5.50
\\

TurboQuant$_{\mathrm{mse}}$
&\method
&7.84
&33.65
&19.42
&26.97
&41.80
&40.78
&31.45
&15.83
&24.26
&21.22
&21.53
&48.00
&82.35
&37.50
&4.00
&56.00
\\

\bottomrule

\end{tabular}
\caption{
Component-ablation results on Llama-3.2-3B with nominal 1-bit residual
compression.
}
\label{tab:app_llama3.2_3b_ablation_component}
\end{table*}

\begin{table*}[t]
\centering
\small
\setlength{\tabcolsep}{2pt}
\renewcommand{\arraystretch}{1.2}

\begin{tabular}{
>{\centering\arraybackslash}p{1.85cm}
>{\centering\arraybackslash}p{3.01cm}
>{\centering\arraybackslash}p{0.65cm}
>{\centering\arraybackslash}p{0.65cm}
*{14}{>{\centering\arraybackslash}p{0.65cm}}
}
\toprule

\multirow[c]{2}{*}[-2.2em]{\textbf{Chunk Size $T_c$}}
&
\multirow[c]{2}{*}[-2.2em]{
  \makecell[c]{\textbf{Side Info}\\\textbf{bits/element}$\downarrow$}
}
&
\multirow[c]{2}{*}[-2.2em]{
  \makecell[c]{\textbf{WT-2}\\\textbf{PPL}$\downarrow$}
}
&
\multirow[c]{2}{*}[-2.2em]{
  \makecell[c]{\textbf{LB}\\\textbf{Avg.}$\uparrow$}
}
&
\multicolumn{14}{c}{\textbf{LongBench Subtasks}}
\\

\cmidrule(lr){5-18}

&
&
&
&
\rotatebox{90}{\footnotesize NarrativeQA}
&
\rotatebox{90}{\footnotesize Qasper}
&
\rotatebox{90}{\footnotesize MFQA-en}
&
\rotatebox{90}{\footnotesize HotpotQA}
&
\rotatebox{90}{\footnotesize 2WikiMQA}
&
\rotatebox{90}{\footnotesize MuSiQue}

&
\rotatebox{90}{\footnotesize GovReport}
&
\rotatebox{90}{\footnotesize QMSum}
&
\rotatebox{90}{\footnotesize MultiNews}
&
\rotatebox{90}{\footnotesize TREC}
&
\rotatebox{90}{\footnotesize TriviaQA}
&
\rotatebox{90}{\footnotesize SAMSum}
&
\rotatebox{90}{\footnotesize PsgCount}
&
\rotatebox{90}{\footnotesize PsgRetr-en}

\\

\midrule



32
&0.28
&7.76
&35.13
&20.95
&28.46
&44.54
&42.13
&33.82
&17.41
&24.66
&21.40
&21.78
&51.00
&81.24
&37.85
&4.12
&62.50
\\

64
&0.14
&7.86
&34.10
&18.38
&26.33
&44.47
&40.87
&32.48
&17.28
&24.37
&21.06
&21.74
&50.50
&80.86
&38.07
&2.50
&58.50
\\

128
&0.07
&7.94
&34.01
&20.22
&26.67
&40.83
&41.59
&32.57
&16.34
&23.84
&20.92
&21.95
&48.00
&82.38
&37.34
&3.50
&60.00
\\

256
&0.04
&7.95
&33.81
&19.42
&25.82
&42.03
&40.34
&32.61
&16.62
&23.77
&21.28
&21.88
&48.50
&81.66
&37.37
&3.00
&59.00
\\

\bottomrule

\end{tabular}
\caption{
Chunk-size ablation on Llama-3.2-3B using HIGGS with nominal 1-bit
residual quantization.
Chunk Size \(T_c\) denotes the number of consecutive tokens sharing one
set of DiagAffine side information.
}
\label{tab:app_llama3.2_3b_ablation_Tc}
\end{table*}

\end{document}